\documentclass[a4paper,fleqn]{cas-dc}

\usepackage[authoryear]{natbib}
\usepackage[switch]{lineno}

\def\tsc#1{\csdef{#1}{\textsc{\lowercase{#1}}\xspace}}
\tsc{WGM}
\tsc{QE}
\tsc{EP}
\tsc{PMS}
\tsc{BEC}
\tsc{DE}

\begin{document}
\let\WriteBookmarks\relax
\def\floatpagepagefraction{1}
\def\textpagefraction{.001}
\shorttitle{}
\shortauthors{Chiang et~al.}

\title [mode = title]{VineFuse: Diffusion-Synthesized Leaves for Label-Efficient Disease Recognition in Grapevine Canopies}                      



\author[1,2]{Chi-En Chiang}






\affiliation[1]{organization={Department of Biological Systems Engineering, University of Nebraska-Lincoln},
            city={Lincoln},
            state={NE},
            country={USA}}

\author[1,2]{Wei-Zhen Liang}[orcid=0000-0001-9454-5682]


\cormark[1]

\ead{wei-zhen.liang@unl.edu}

\author[3]{Jingqiu Chen}
\author[1,2]{Xin Qiao}
\author[4]{Violeta Tsolova}
\author[5]{Haw Yen}
\author[6]{Stephen Scott}
\author[1,2]{Zonglin Yang}
\author[1,2]{Fuchen Li}




\affiliation[2]{organization={Panhandle Research and Extension Center, University of Nebraska-Lincoln},
            city={Scottsbluff},
            state={NE},
            country={USA}}

\affiliation[3]{organization={Biological Systems Engineering, College of Agriculture and Food Sciences, Florida A\&M University}, city={Tallahassee}, state={FL}, country={USA}}

\affiliation[4]{organization={Center for Viticulture \& Small Fruit Research, Florida A\&M University}, city={Tallahassee}, state={FL}, country={USA}}

\affiliation[5]{organization={USDA-ARS, National Soil Erosion Research Laboratory}, city={West Lafayette}, state={IN}, country={USA}}

\affiliation[6]{organization={School of Computing, University of Nebraska-Lincoln},
             city={Lincoln},
             state={NE},
             country={USA}
}

\cortext[1]{Corresponding author}



\begin{abstract}
Most grapevine disease recognition studies rely on close-up imagery and extensive manual annotation. This study presents VineFuse, a pipeline that recognizes foliar disease in whole-canopy images from fixed edge computing cameras using few annotated images. In 2024, eight cameras collected 1,500 images of muscadine grapevines at a research vineyard in Florida, and each canopy was divided into 640 $\times$ 640 px tiles. The tiles of 100 images were labeled background, diseased (angular leaf spot or black rot), or healthy, and the other 44,205 tiles were left unlabeled. Two diffusion models turned healthy leaves in the training tiles into diseased ones: a harmonization model matched a pasted diseased leaf from a public dataset to the lighting and color of the canopy, and an in-place translation model redrew a healthy leaf as diseased. A ConvNeXt~V2-Tiny encoder was pretrained with self-supervision on the unlabeled tiles, and classifiers were trained on the real tiles of 5 to 62 annotated images, alone or with harmonized or translated tiles. On 500 test tiles from the 2026 season, classifiers trained on five annotated images reached a macro-F1 of 0.537 with real tiles alone, 0.786 with harmonized tiles, and 0.855 with translated tiles; with all 62 images, 0.689, 0.878, and 0.937. Classifiers trained on five annotated images with synthetic tiles outperformed those trained on all 62 without them. Exported to NCNN, a classifier trained with translated tiles processed an image on the camera's Raspberry Pi~5 in at most 195.7~s, within the 30-min capture interval.
\end{abstract}


\begin{highlights}
\item Muscadine foliar disease was recognized in whole-canopy images from edge cameras.
\item Two diffusion models turned healthy leaves in the training tiles into diseased ones.
\item Classifiers trained on real tiles alone lost accuracy in a later season.
\item Synthetic tiles let 5 annotated images outperform 62 without them in a later season.
\item On the camera's Raspberry Pi 5, the classifier mapped a canopy in at most 195.7 s.
\end{highlights}


\maketitle


\section{Introduction}

Grapes (\textit{Vitis} spp.) are the highest-value noncitrus fruit crop in the United States, with utilized production valued at \$5.83 billion in 2025~\citep{usda2026noncitrus}. The muscadine grape (\textit{Muscadinia rotundifolia} (Michx.) Small, syn. \textit{Vitis rotundifolia} Michx.) is native to the southeastern United States, tolerates the insect and disease pressure of the region, and resists Pierce's disease, which prevents extensive cultivation of the European grape (\textit{V. vinifera} L.) in Florida~\citep{andersen2020muscadine}. The warm, humid climate of the Southeast, however, favors the fungi that cause fruit and foliar diseases of muscadine~\citep{smith2013fungicide}. Black rot (\textit{Guignardia bidwellii}) and angular leaf spot (\textit{Mycosphaerella angulata}) are among the most common diseases of muscadine~\citep{andersen2020muscadine, srsfc2024muscadine} and were the main diseases observed in the vineyard examined in this study during the 2024 to 2026 seasons, appearing from late June and becoming more pronounced until harvest. Black rot appears on leaves as small, round spots with tan centers and darker brown borders, often with tiny black specks (pycnidia) visible inside the spot~\citep{andersen2020muscadine, msu2024muscadine, szabo2023blackrot}, and can complete several infection cycles in one season~\citep{szabo2023blackrot}. Angular leaf spot appears as yellow spots that turn brown in the center, with edges that stop at the leaf veins and give the spots an angular shape rather than a round one~\citep{msu2024muscadine, srsfc2024muscadine}.

Both diseases can reduce yield. In susceptible grape cultivars, heavy black rot infection in unprotected vineyards can destroy the entire crop~\citep{szabo2023blackrot}. Angular leaf spot acts through leaf loss: premature defoliation lowers vine vigor and yield~\citep{msu2024muscadine}, and the added vine stress can reduce fruit quality and vine longevity~\citep{andersen2020muscadine}. These two diseases are typically managed with protective fungicides, with regional guidelines recommending applications from bud break until veraison for black rot and season-long coverage for angular leaf spot~\citep{conner2024muscadine}. Such schedules require repeated spraying: full-season programs tested in Mississippi used 8 to 12 applications at 10-day intervals from bloom to harvest~\citep{smith2013fungicide}. However, fungicides are costly to purchase and apply, and full-season spraying is not always necessary: in one of those trials, four early-season applications controlled berry diseases as effectively as eight full-season applications~\citep{smith2013fungicide}. In Florida, moreover, many muscadine cultivars can be grown without pesticides, and fungicides are advised mainly when blemish-free berries are needed for the fresh market~\citep{andersen2020muscadine}. Limiting applications to periods when disease pressure justifies the cost can therefore lower production expenses, but such a reduced program depends on knowing when symptoms appear in the canopy and how fast they spread.

Growers currently rely on scouting to track foliar disease, inspecting vines on repeated walks through the vineyard and judging symptoms visually~\citep{conner2024muscadine, srsfc2024muscadine}. However, scouting is especially difficult for black rot and angular leaf spot, whose lesions are small, numerous, and scattered across dense foliage under variable field illumination. It is also subjective and too labor-intensive to examine every vine, so it typically covers only a small fraction of the leaves in a block~\citep{abdelghafour2020downymildew, boulent2020flavescence, hernandez2024downymildew}. Computer vision can address these limitations of manual scouting: images can be captured far more frequently than vines can be inspected by hand, and a model judges every image by the same criteria. Such a model can be built with deep learning, which now outperforms hand-designed image features for plant disease recognition and takes the form of classification, detection, or segmentation models~\citep{liu2021plantdisease}. Public datasets have accelerated this progress, most notably PlantVillage, a widely used collection of leaf images acquired under controlled conditions~\citep{hughes2015open}. Using 54,306 PlantVillage images, \citet{mohanty2016using} reported 99.35\% accuracy on held-out images of the same dataset, but accuracy fell to about 31\% on small sets of images collected independently from online sources. This drop shows how much accuracy a model trained under controlled conditions can lose in different imaging settings. More varied datasets followed, such as PlantDoc, with 2,598 internet-sourced images, and the Plant Pathology Challenge 2020 dataset, with 3,651 field images of apple leaves~\citep{singh2020plantdoc, thapa2020plantpathology}. Although these datasets broaden the range of backgrounds and symptoms, their crops, viewpoints, and disease categories do not necessarily match a target vineyard.

Within grapevine disease recognition, published studies vary in both imaging environment and scale, from single leaves in controlled settings to whole canopies in the field. Many rely on single-leaf photographs on uniform backgrounds, including the grape classes of PlantVillage and newer collections such as a 2,726-image dataset of leaves photographed in a vineyard, with the background removed afterward~\citep{hughes2015open, dharrao2025grapedataset}. Using a public grape-leaf dataset, \citet{karim2024grapeedge} deployed a lightweight MobileNetV3 classifier on a Jetson Nano, demonstrating edge-device feasibility while leaving field vineyard imagery to future work. Segmentation models can outline lesions on individual leaves in both laboratory and natural scenes, but they require pixel-level masks for training~\citep{zhang2023lrt, zhang2024gmamba}. Other studies have also used vineyard backgrounds: \citet{xie2020grapedetector} trained an improved Faster R-CNN detector on grape leaves in laboratory and field scenes, and \citet{lazcano2025grapeedge} trained edge-deployed detectors on smartphone photographs of individual leaves and field plants for red blotch and leafroll recognition. Even in these field studies, however, a person still chooses which leaves or plants to photograph. Such images differ from what a monitoring camera records, which also includes healthy foliage, shaded and overlapping leaves, and the surrounding vineyard background.
\par
Fewer studies address disease recognition directly on whole-canopy images, and they generally follow two approaches. The first segments lesions pixel by pixel: \citet{abdelghafour2020downymildew} detected downy mildew on whole vines using color and structure descriptors, probabilistic tissue modeling, and seed-growth segmentation, while \citet{liu2022foliarsegmentation} segmented downy mildew and powdery mildew with a semantic segmentation model. The second approach classifies regions of the canopy image instead of outlining individual lesions. \citet{boulent2020flavescence} trained a patch classifier for Flavescence dor\'ee symptoms and converted it into a fully convolutional network to map affected areas coarsely, \citet{hernandez2024downymildew} classified sliding-window sub-images as symptomatic or asymptomatic for downy mildew, and \citet{li2023uavgrape} trained on PlantVillage leaves to classify leaf clusters photographed by an unmanned aerial vehicle (UAV) after a segmentation model isolated the leaves. Together, these three studies show that a patch or tile classifier can localize disease in canopy images without lesion outlines. Even so, accuracy does not always transfer across cultivars; for example, patch-level detection dropped sharply on a cultivar that had no positive disease examples in training~\citep{boulent2020flavescence}.

Most of these canopy images were collected from moving platforms. Cameras were mounted on a vineyard tractor with a xenon flash~\citep{abdelghafour2020downymildew}, on a utility vehicle with strobe lights and a GPS receiver~\citep{liu2022foliarsegmentation}, and on a ground vehicle that photographed the canopy while moving~\citep{hernandez2024downymildew}. A UAV photographed leaf clusters from a low height~\citep{li2023uavgrape}, and \citet{morellos2024iot} ran lightweight classifiers on a Raspberry Pi~4 that was carried by hand or mounted on an unmanned ground vehicle. Such platforms see a vine only when they pass it. A fixed camera works differently: it photographs the same vine on a fixed schedule, producing a consistent record of where symptoms occur and how they progress through the season. \citet{kontogiannis2024cloud} sent images from solar-powered camera units at the vines, as well as from UAVs, to a cloud server for downy mildew detection, and BudCAM, the edge computing camera used in this study, was built on a Raspberry Pi~5, installed above muscadine vines to monitor bud break, and ran its detector on the device~\citep{chiang2025budcam}. Running the model on a fixed camera places a condition on it: inference runs on a low-power computer, so the model must be small. Labeling poses another challenge: each camera collects thousands of images in a season, but only a small share can be annotated at an affordable cost.

Most of the images a camera collects therefore remain unlabeled, but they can still be used through self-supervised pretraining, which learns image features without labels. A masked autoencoder, for example, learns by reconstructing masked parts of an image~\citep{he2022masked}, and ConvNeXt~V2 extends this pretraining to convolutional networks~\citep{woo2023convnextv2}. Continuing self-supervised pretraining on images of a new domain from an existing pretrained model speeds up convergence and improves accuracy~\citep{reed2022self}, so unlabeled vineyard images can adapt an encoder to the vineyard before it is trained on the annotated images. Pretraining, however, does not add diseased examples, and these are scarce: when canopy images are divided into tiles, the tiles showing clear symptoms are far fewer than those of healthy foliage and background such as sky, grass, or trellises. Annotating more images and keeping only their diseased tiles can balance the classes, but each image contributes few such tiles, so this comes at a high annotation cost.

Synthetic augmentation can add these diseased examples instead. The simplest synthetic example is made by copying an object from one image and pasting it into another~\citep{ghiasi2021copypaste}. For disease recognition, the object can be a diseased leaf from a public dataset, but such a leaf keeps the lighting and color of its source image. Image harmonization adjusts a pasted object so that its appearance matches the surrounding scene~\citep{tsai2017deep, cong2020dovenet}, and intrinsic harmonization corrects the object's albedo (surface reflectance) and shading (illumination) separately~\citep{careaga2023intrinsic}. Alternatively, a healthy leaf can be converted into a diseased one in place: LeafGAN did so with attention-guided image translation that kept the background, and improved disease classification on images from farms not used for training~\citep{cap2022leafgan}. Diffusion models, which generate an image by learning to reverse a gradual noising process~\citep{ho2020denoising}, have surpassed generative adversarial networks (GANs) in image quality~\citep{dhariwal2021diffusion}. Latent diffusion models such as Stable Diffusion run this process on a compressed representation of the image~\citep{rombach2022high}, and ControlNet conditions them on spatial inputs such as edge, depth, or segmentation maps~\citep{zhang2023adding}. In agriculture, \citet{muhammad2023diffusionplants} augmented grape and tomato leaf images by diffusion-based inpainting but evaluated only the quality of the images, whereas diffusion-generated images improved weed classification~\citep{chen2024synthetic} and weed detection~\citep{modak2024enhancing}. These classifiers and detectors, however, were tested on held-out images of the same datasets. For canopy monitoring, synthesis must keep recognizable symptoms while placing them in plausible leaf and canopy contexts, and a classifier trained with synthetic images must be tested on real images acquired independently of its training data.

For disease recognition in fixed-camera images of the whole canopy, it is not known how few annotated images a classifier needs, whether synthetic diseased tiles can reduce that number, or whether the classifier stays accurate in a later season. To the authors' knowledge, such recognition has also not been reported for muscadine. This study thus presents VineFuse, a label-efficient pipeline for recognizing foliar disease in whole-canopy images of muscadine grapevines from fixed edge computing cameras. The goal was a classifier that assigns each canopy tile to background, diseased, or healthy, runs on the camera, is trained on as few annotated images as possible, and remains accurate in a season it was not trained on. Its diseased class covers both black rot and angular leaf spot. The specific objectives were to: (1) pretrain a ConvNeXt~V2-Tiny encoder, small enough to run on the Raspberry Pi~5 in the camera, on unlabeled vineyard tiles by self-supervision, and compare it with the same encoder pretrained on ImageNet-1K~\citep{deng2009imagenet} only; (2) develop two diffusion models that turn the healthy leaves in tiles of the annotated images into diseased ones, one by harmonizing a pasted diseased leaf from a public dataset with the canopy and the other by redrawing a healthy one in place, and select variants of each for synthesis; (3) train classifiers on the real tiles of 5 to 62 annotated images, alone or with pasted tiles or synthetic tiles, and evaluate them on held-out cameras of 2024 and on the 2026 season, with lower cameras and five vines not monitored in 2024; and (4) map the diseased share of the canopy in whole images and through the season, and measure the processing time of the classifier on the Raspberry Pi~5.

The main contributions of this study are threefold. (1) Disease recognition in fixed-camera canopy images was posed as three-class tile classification. On the Raspberry Pi~5 in the camera, the classifier processed an image within the 30-min interval between captures, so that each camera can report how much of its vine's canopy is diseased throughout the season. (2) Diseased training tiles were synthesized from the annotated images themselves by editing only the healthy leaves in real canopy tiles. The harmonization model was conditioned on the albedo and shading around the pasted leaf, and the in-place translation model learned from unpaired healthy and diseased vineyard leaves. Variants of each model were selected with scores that weigh two competing goals, lesion preservation against harmonization and disease generation against realism, respectively, rather than image quality alone. (3) Without synthetic tiles, more annotated images raised macro-F1 much more on held-out cameras of the training season than on a later season. With synthetic tiles from the trained diffusion models, classifiers trained on the tile labels of five images reached a higher macro-F1 on the later season than classifiers trained on those of 62 images without them.

\section{Materials and Methods}\label{sec:methods} 

\begin{figure*}[t]
        \centering
        \includegraphics[width=\textwidth]{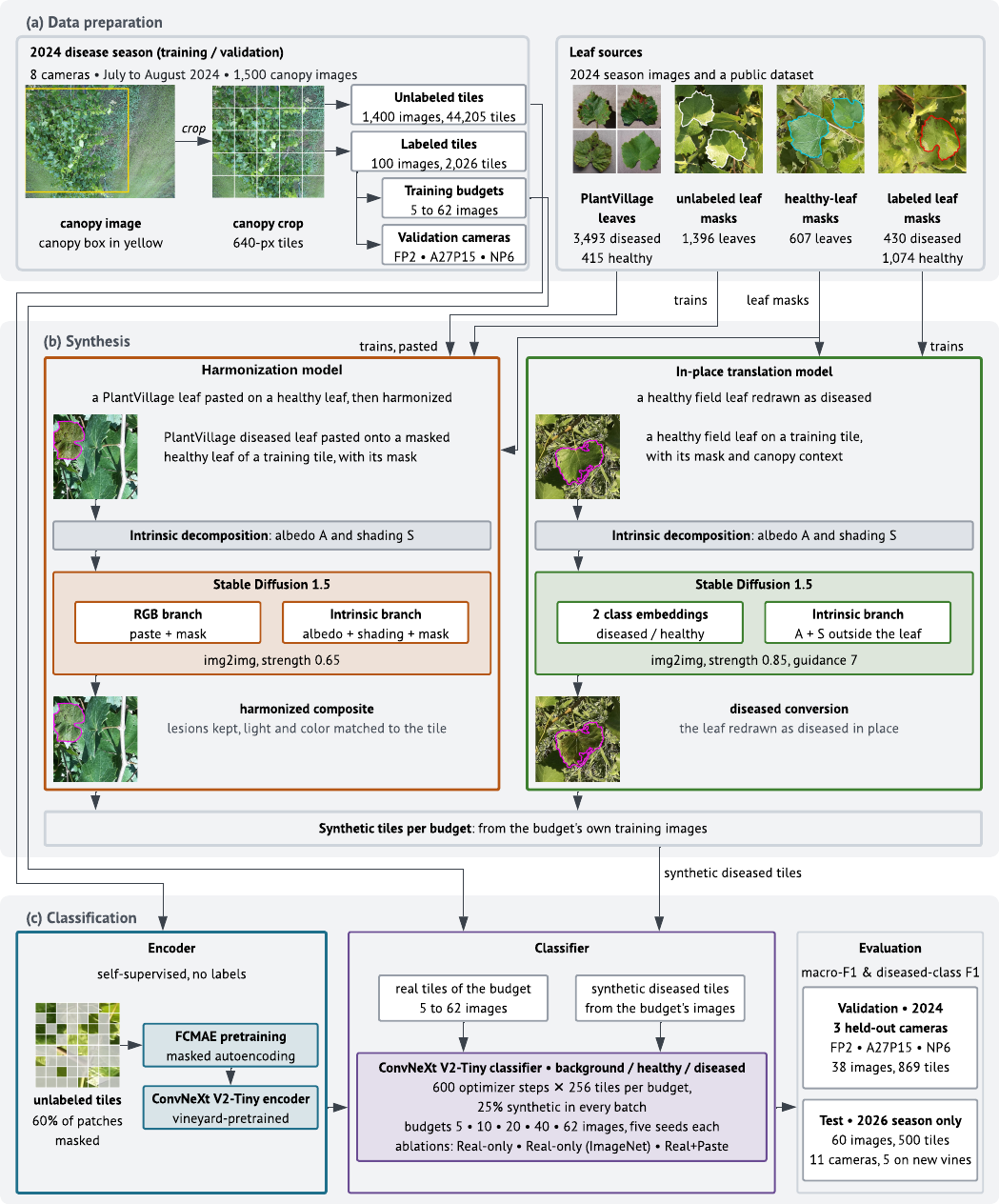}
\caption{Overview of VineFuse. (a) Data preparation. Each image of the 2024 disease season was cropped to
its canopy box (yellow) and split into $640 \times 640$~px tiles; the labeled tiles of five cameras were used for training, at budgets of 5 to 62 annotated images, and those of the other three cameras for validation. Leaves were segmented with the Segment Anything Model on the 2024 images (outlines: white, unlabeled; cyan, healthy; red, diseased) or taken from PlantVillage. (b) Synthesis. The harmonization model matched the lighting and color of a PlantVillage diseased leaf pasted over a healthy leaf to the surrounding canopy, and the in-place translation model redrew a healthy leaf as diseased; both edited the healthy leaves of each budget's training images. (c) Classification. The encoder was pretrained with a fully convolutional masked autoencoder (FCMAE) on the unlabeled tiles, and the classifier was trained on the real and synthetic tiles of each training budget and evaluated on the validation cameras and the 2026 test set.}
        \label{fig:overview}
\end{figure*}

VineFuse consists of three stages (Fig.~\ref{fig:overview}): data preparation, the synthesis of diseased tiles, and tile classification. First, the images were cropped to the canopy and split into tiles, and the tiles and leaves were annotated (Section~\ref{sec:dataset}). Second, two diffusion models were trained to synthesize diseased tiles by editing the healthy leaves on healthy tiles: one by harmonization, in which a diseased leaf from a public dataset was pasted over a healthy leaf and its lighting and color were matched to the surrounding canopy, and one by in-place translation, in which a healthy leaf was redrawn as diseased (Section~\ref{sec:diffusion}). Finally, the encoder of the classifier was pretrained on tiles without labels, and the classifier was trained on labeled and synthetic tiles from different numbers of annotated images to test how few annotated images are enough (Section~\ref{sec:classifier}).

\subsection{Dataset}\label{sec:dataset}
Images were collected from muscadine grapevines (\textit{Muscadinia rotundifolia} (Michx.) Small) of two cultivars, `Floriana' and `Noble', and one advanced selection, A27, at the Center for Viticulture and Small Fruit Research of Florida A\&M University (Tallahassee, FL, USA), in 2024 and 2026. The images were taken with BudCAM, a custom-designed edge computing camera originally developed to monitor bud break~\citep{chiang2025budcam} (Fig.~\ref{fig:tile-classification}a); its bud detection model was not used in this study. Each camera was built on a Raspberry Pi~5 with a 16-megapixel Arducam camera module and photographed its vine every 20~min in 2024 and every 30~min in 2026, from 07:00 to 19:00. Each image measured $4,656 \times 3,496$~px. Only the images taken during the disease season, from the time disease spots became clearly visible on the leaves until harvest, were used. In 2024, the cameras were mounted 1~m above the cordon, and the dataset comprised all 1,500 images taken by eight cameras from July 1 to August 15. In 2026, the cameras were mounted 0.3~m above the cordon, and the dataset comprised all 12,030 images taken by 11 cameras from July 1 to August 16 (Table~\ref{tbl:cameras}). The cameras were lowered in 2026 so that small lesions covered more pixels. Six of the 11 cameras were installed at the same locations as in 2024 (A27P15, A27P16, A27P17, FP2, NP2, and NP6), and the other five (FP6, FP15, FP16, NP10, and NP12) were installed on vines that were not monitored in 2024. The diseases observed were mainly angular leaf spot and black rot. The images were annotated in two ways, one for each kind of model (Fig.~\ref{fig:overview}a): (1) tile classification, for training and evaluating the classifier, and (2) leaf segmentation, for training and evaluating the diffusion models and locating the leaves they edited.

\begin{table*}[width=\textwidth,cols=9,pos=t]
\caption{Images and labeled tiles per camera in the 2024 and 2026 seasons.}\label{tbl:cameras}
\footnotesize
\begin{tabular*}{\tblwidth}{@{} LLLLRRRRR@{}}
\toprule
 & & & & & \multicolumn{4}{c}{Labeled tiles} \\
\cmidrule(l){6-9}
Season & Camera & Cultivar or selection & Classifier split & Images & Source images & Background & Diseased & Healthy \\
\midrule
2024 & A27P15  & A27        & validation & 226 & 13 & 156 &  26 &  99 \\
     & A27P16  & A27        & training   & 159 & 12 & 197 &   0 &  76 \\
     & A27P17  & A27        & training   & 241 & 13 & 125 &  18 &  70 \\
     & FP2  & Floriana   & validation & 154 & 13 & 186 &  76 &  50 \\
     & FP4  & Floriana   & training   & 174 & 12 & 140 &  31 &  21 \\
     & NP2  & Noble      & training   & 261 & 12 &  71 &   5 & 189 \\
     & NP4  & Noble      & training   & 140 & 13 &  72 &   2 & 140 \\
     & NP6  & Noble      & validation & 145 & 12 &  57 &   3 & 216 \\
\addlinespace
     & \multicolumn{3}{@{}l}{Training cameras}   &   975 &  62 &   605 &  56 & 496 \\
     & \multicolumn{3}{@{}l}{Validation cameras} &   525 &  38 &   399 & 105 & 365 \\
     & \multicolumn{3}{@{}l}{Total}              & 1,500 & 100 & 1,004 & 161 & 861 \\
\midrule
2026 & A27P15  & A27        & test & 1,118 & 6 & 15 & 26 & 27 \\
     & A27P16  & A27        & test & 1,139 & 5 & 25 &  7 & 15 \\
     & A27P17  & A27        & test & 1,140 & 6 & 20 &  8 & 21 \\
     & FP2  & Floriana   & test & 1,135 & 5 & 13 & 30 &  2 \\
     & FP6  & Floriana   & test & 1,139 & 5 & 19 & 12 &  6 \\
     & FP15 & Floriana   & test & 1,142 & 6 &  1 & 43 &  2 \\
     & FP16 & Floriana   & test & 1,139 & 6 &  1 & 34 & 22 \\
     & NP2  & Noble      & test & 1,135 & 5 &  0 & 20 & 17 \\
     & NP6  & Noble      & test &   653 & 6 &  0 & 20 & 23 \\
     & NP10 & Noble      & test & 1,161 & 6 & 30 &  5 &  9 \\
     & NP12 & Noble      & test & 1,129 & 4 &  1 &  9 & 17 \\
\addlinespace
     & \multicolumn{3}{@{}l}{Total}              & 12,030 & 60 & 125 & 214 & 161 \\
\bottomrule
\end{tabular*}

\vspace{4pt}
\parbox{\tblwidth}{\footnotesize Images: all images of the disease season (2024: July 1 to August 15; 2026: July 1 to August 16). Camera NP6 did not operate at the start of the 2026 season. Classifier split: the camera's role in training and evaluating the classifier. Labeled tiles: $640 \times 640$~px tiles cut from the source images (a subset of the season's images) and labeled background, diseased, or healthy; only tiles used for classifier training, validation, or testing are counted (Section~\ref{sec:tile-annotation}). Cameras with the same identifier in both seasons were installed at the same location (Section~\ref{sec:dataset}).}
\end{table*}

\subsubsection{Tile Classification}\label{sec:tile-annotation}

\begin{figure*}[t]
        \centering
        \includegraphics[width=\textwidth]{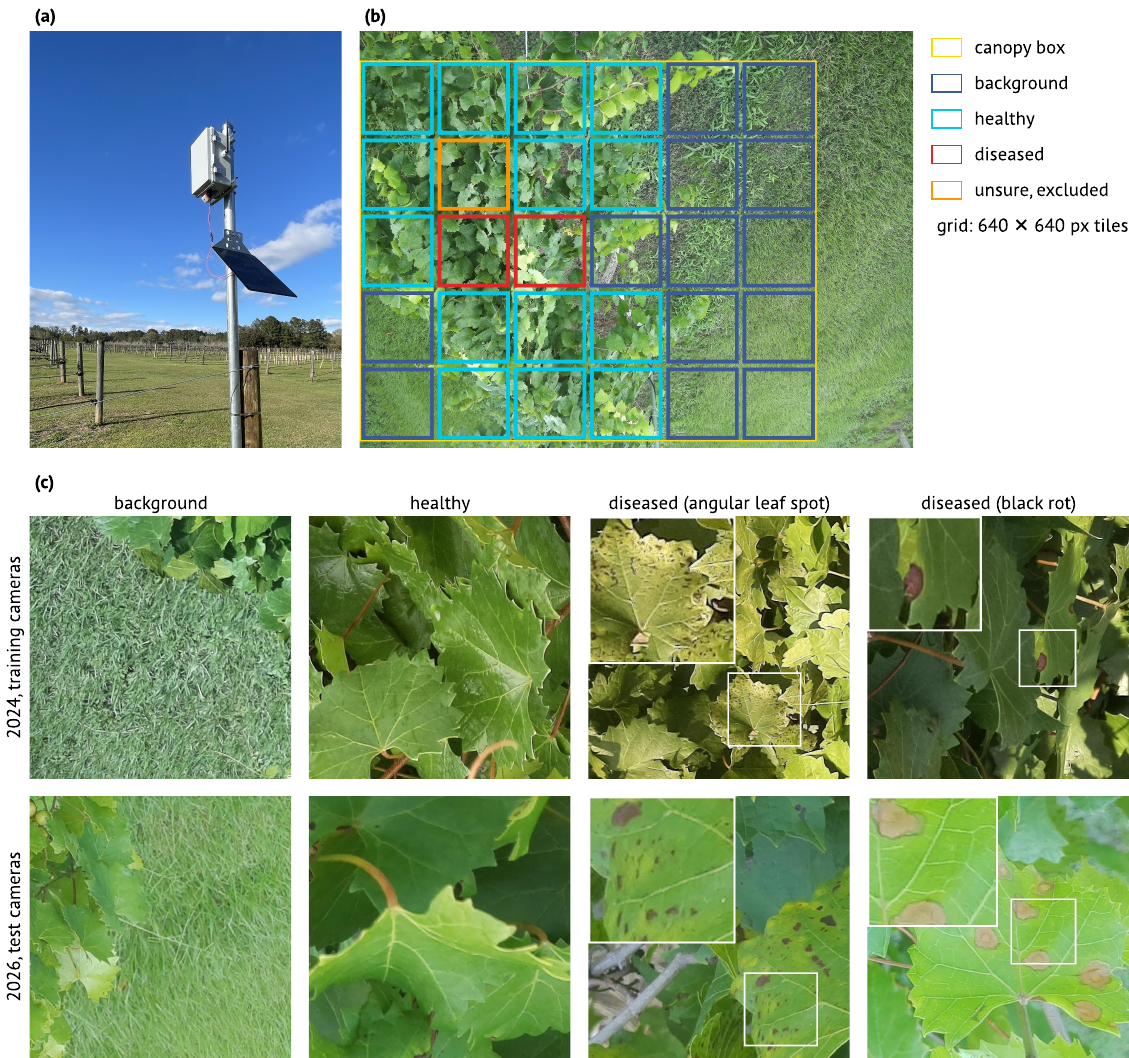}
         \caption{Image acquisition and tile labels. (a) A BudCAM in the vineyard (2024). (b) An image of the 2024 disease season from training camera A27P17 (July 25, 2024) with its canopy box and its $640 \times 640$~px tiles outlined by label. (c) Example tiles of each class from the 2024 training cameras (top) and the 2026 test cameras (bottom); white boxes mark the symptoms enlarged in the insets.}
        \label{fig:tile-classification}
\end{figure*}

In each image, only the canopy showed the leaves of the vine under observation, so each image was cropped to a bounding box around its canopy, hereafter the canopy box. These boxes were drawn manually on all 1,500 images of the 2024 disease season, which were then used to train a YOLO11m canopy detector~\citep{khanam2024yolov11}, similar to the cordon detector of \citet{chiang2025budcam}, so that new images could be cropped automatically. The detector was trained on 1,200 of these images, validated on 150, and tested on the remaining 150, on which it reached an mAP@50 of 0.944. Each box was enlarged or shrunk deliberately so that its width and height were multiples of 640~px.
\par
One hundred images from the 2024 disease season (eight cameras, 12 or 13 images per camera) and 60 images from the 2026 disease season (11 cameras, 4 to 6 images per camera) were selected to range from canopies with few symptoms to heavily diseased ones. The 2024 images were cropped with their manual boxes and the 2026 images with the detector, and each crop was split into $640 \times 640$~px tiles (Fig.~\ref{fig:tile-classification}b). The remaining 1,400 images of the 2024 disease season were cropped and split in the same way but not labeled, giving 44,205 tiles, which were used to pretrain the classifier's encoder (Section~\ref{sec:pretraining}).
\par
The tiles were labeled by annotators who had been trained by specialists at the viticulture center of Florida A\&M University to recognize the symptoms of angular leaf spot and black rot. Each tile was labeled background, diseased, or healthy in Roboflow (version 1.4.1)~\citep{roboflow2024website}, with the following rules applied in order of priority: background first, then diseased, then healthy. A tile was labeled background if grapevine leaves covered less than 50\% of it (for example, when soil, sky, grass, trellises, or posts dominated it) or if its leaves were too small or blurred for their health to be judged. The 50\% threshold applied even when a small lesion was visible, so that the classifier would not associate soil or trellises with disease. Any other tile was labeled diseased if at least one visible leaf showed clear disease symptoms, even when the symptoms covered less than 10\% of the tile and the rest of it appeared healthy, and healthy if all visible leaves appeared healthy.
\par
To keep false positives out of the diseased class, a symptom was counted as disease only when it could be identified as such with confidence. Marks with a non-disease cause, such as wind tears or holes without yellow or brown margins, or deep shadows resembling dark spots, were not counted as disease. Tiles whose symptoms could not be confidently identified as either disease or non-disease were labeled unsure and excluded from training, validation, and testing.
\par
In total, the 100 selected images of the 2024 disease season, hereafter the annotated images, gave 2,026 labeled tiles: 1,004 background, 161 diseased, and 861 healthy (Table~\ref{tbl:cameras}). They were split by camera: the tiles of the 62 images from five cameras (A27P16, A27P17, FP4, NP2, and NP4) were used for training and those of the 38 images from the other three (A27P15, FP2, and NP6, one per cultivar or selection) for validation. Only 56 of the 1,157 training tiles, less than 5\%, were diseased. From the 60 images of the 2026 disease season, 500 tiles were obtained for testing: 125 background, 214 diseased, and 161 healthy. Diseased tiles were deliberately over-represented in the 2026 set, at 43\% of the test tiles against 8\% of the labeled tiles of 2024, so that the recall of the diseased class could be measured on enough tiles.

\subsubsection{Leaf Segmentation}\label{sec:leaf-annotation}

\begin{figure*}[t]
        \centering
        \includegraphics[width=\textwidth]{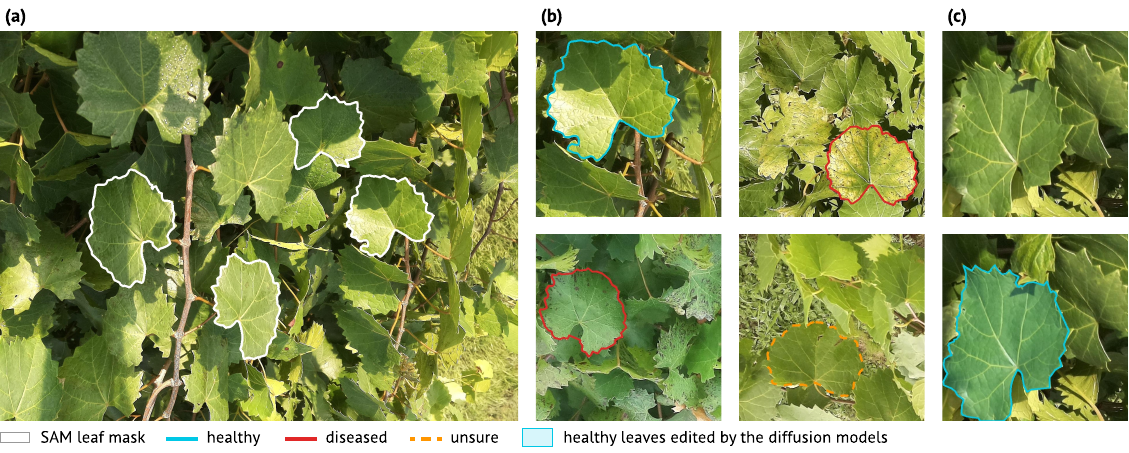}
        \caption{Leaf segmentation. (a) A canopy-cropped image of the 2024 disease season from training camera NP4 (August 8, 2024) with its leaves in the first set outlined. (b) Leaves labeled for the second set: a healthy leaf from the image in (a) (top left), two diseased leaves (top right and bottom left), and an unsure leaf, which was dropped (bottom right). (c) A tile labeled healthy (top) and the same tile with its healthy leaf segmented (bottom), illustrating the leaves that the diffusion models edited to generate synthetic diseased tiles.}
        \label{fig:leaf-segmentation}
\end{figure*}

Three sets of leaf masks were built: one to train the harmonization model, one to train the in-place translation model, and one marking the leaves that both models edited. For the first set, the Segment Anything Model (SAM)~\citep{kirillov2023segment} was applied to each of the 1,500 canopy-cropped images of the 2024 disease season. SAM's automatic mask generator ran on each image without a prompt. Masks were dropped if they had a bounding box wider or taller than 640~px, or were split into more than one piece. Masks covering 10 to 60\% of a tile (40,960--245,760~px) were then kept and checked visually, which yielded 1,396 leaves in total, hereafter called the unlabeled leaf masks (Fig.~\ref{fig:leaf-segmentation}a).
\par
For the second set, each leaf also needed a label, diseased or healthy. Each of the 1,396 leaves was therefore labeled manually (Fig.~\ref{fig:leaf-segmentation}b), and 175 leaves were dropped: 94 were labeled unsure, and the other 81 lay on the tiles labeled healthy in Section~\ref{sec:tile-annotation} and were reserved for generating synthetic tiles. This left 1,221 labeled leaves. Because diseased leaves were few, the smallest accepted mask was then lowered from 10 to 5\% of a tile, and another 283 leaves were reviewed, labeled, and added. In total, the second set, hereafter called the labeled leaf masks, comprised 1,504 leaves: 430 diseased and 1,074 healthy.
\par
For the third set, 607 healthy leaves on 244 tiles of the training cameras labeled healthy in Section~\ref{sec:tile-annotation}, hereafter called the healthy-leaf masks, were segmented (Fig.~\ref{fig:leaf-segmentation}c), including the 81 leaves set aside from the second set. These were the leaves that the diffusion models edited to generate synthetic diseased tiles for training the classifier.
\par
The first two sets were drawn from the images of all eight 2024 cameras. The three validation cameras were therefore held out from classifier training only: their images also supplied unlabeled tiles for the encoder and leaves for the diffusion models. No 2026 image was used to train the canopy detector, the encoder, the diffusion models, or the classifier, so the 2026 test set was the only set unseen by every model.

\subsubsection{Public Dataset}\label{sec:plantvillage}
The public dataset used in this study was PlantVillage~\citep{hughes2015open}, a collection of 54,306 photos of healthy and diseased leaves of 14 crop species, each photographed individually on a plain background~\citep{mohanty2016using}. Its grape photos show healthy leaves and leaves with one of three diseases: black rot, esca (black measles), and leaf blight (Isariopsis leaf spot). Black rot is thus the only disease shared with this study; angular leaf spot is not included. Each of these grape photos was checked visually, and 3,493 diseased and 415 healthy photos were kept for training. Twelve further diseased photos, of leaves not in this set, were held out for model selection (Section~\ref{sec:harmonization}). Each photo came with a mask of its leaf, which was used to cut the leaf out of the photo. These segmented leaves were used together with the unlabeled leaf masks (Section~\ref{sec:leaf-annotation}) to train the harmonization model and to synthesize diseased tiles for training the classifier.

\subsection{Diffusion Models}\label{sec:diffusion}
Two diffusion models were trained to synthesize diseased tiles by editing the leaves marked by the healthy-leaf masks (Section~\ref{sec:leaf-annotation}; Fig.~\ref{fig:overview}b). Both models worked on a leaf window, a $512 \times 512$~px image around a single leaf, rather than on a whole tile ($640 \times 640$~px), and the edited leaf was then put back into its tile. Every healthy leaf marked on a tile was edited in this way, and the resulting tile, labeled diseased, is hereafter called a synthetic tile. The first, the \textbf{harmonization model}, took a window in which a PlantVillage diseased leaf had been pasted over a healthy leaf and adjusted the pasted leaf so that its lighting and color matched the surrounding canopy. The second, the \textbf{in-place translation model}, redrew a healthy leaf as diseased in place, generating disease symptoms on the leaf itself rather than replacing it.
\par
Both models were built on Stable Diffusion 1.5~\citep{rombach2022high}, a latent diffusion model in which an image is encoded by a variational autoencoder (VAE) into a smaller representation (the latent), noise is then added to the latent, and a U-Net is trained to predict that noise. Each model was conditioned on extra images through ControlNet~\citep{zhang2023adding}, a trainable branch attached to the U-Net. ControlNet is usually trained with the U-Net frozen, which preserves what Stable Diffusion learned from its large training set and costs less. In contrast, fine-tuning the U-Net as well lets the whole model adapt to field leaves but may overfit the small leaf datasets. Each model was therefore trained in both settings: with the U-Net frozen and with the U-Net fully fine-tuned. At generation, both models edited the leaf window with image-to-image editing (img2img)~\citep{meng2021sdedit}: the input window is encoded, noised up to strength $s$, and denoised, so that a larger $s$ allows larger changes to the input. Denoising followed a 30-step denoising diffusion implicit model (DDIM) schedule~\citep{song2020denoising}, starting from the step that matches $s$.
\par
The training objectives and configuration described next were common to both models. Section~\ref{sec:intrinsic} describes the intrinsic decomposition used as a ControlNet condition by most variants of both models, and Sections~\ref{sec:harmonization} and \ref{sec:translation} describe the two models, whose training data, reference configurations, and generation are compared in Table~\ref{tbl:diffusion-settings}.

\begin{table*}[width=\textwidth,cols=3,pos=t]
\caption{Training data, model, training configuration, and generation of the two diffusion models. The model and training settings are those of each model's reference configuration.}\label{tbl:diffusion-settings}
\footnotesize
\begin{tabular*}{\tblwidth}{@{} >{\raggedright\arraybackslash}p{96pt} @{\extracolsep{\fill}} >{\raggedright\arraybackslash}p{184pt} >{\raggedright\arraybackslash}p{184pt} @{}}
\toprule
& Harmonization & In-place translation \\
\midrule
\multicolumn{3}{@{}l}{\textit{Training data}} \\
Training set & 13,766 pairs from 1,187 vineyard and 3,322 PlantVillage windows & 1,271 windows: 908 healthy, 363 diseased \\
Validation set & 2,426 pairs from 209 vineyard and 586 PlantVillage windows & 233 windows: 166 healthy, 67 diseased \\
Task & Self-supervised reconstruction & Class-conditioned denoising, unpaired \\
\cmidrule{1-3}
\multicolumn{3}{@{}l}{\textit{Model}} \\
ControlNet branches & RGB branch: window and $M$; intrinsic branch: albedo, shading, and $M$ & Intrinsic branch: albedo and shading set to zero inside the leaf, and $M$ \\
Text conditioning & Empty prompt & Class embedding, healthy or diseased ($77 \times 768$) \\
Trained & U-Net, both branches & U-Net, branch, class embeddings \\
\cmidrule{1-3}
\multicolumn{3}{@{}l}{\textit{Training configuration}} \\
Steps & 40,000 & 20,000 \\
Learning rate & U-Net $2 \times 10^{-6}$; branches $1 \times 10^{-5}$ & U-Net and branch $1 \times 10^{-5}$; embeddings $5 \times 10^{-4}$ \\
Batch size & 8 & 8, half diseased \\
Embedding dropout & -- & 1 step in 6 \\
Weights used & Final step & EMA (decay 0.9999) at the final step \\
\cmidrule{1-3}
\multicolumn{3}{@{}l}{\textit{Generation}} \\
Input & PlantVillage diseased leaf pasted over a healthy vineyard leaf & Healthy vineyard leaf \\
Strength $s$ & 0.65 & 0.85 \\
Guidance & None & Healthy to diseased tag, $w = 7$ (Eq.~\ref{eq:cfg}) \\
Latent blending & None & Outside the leaf mask, eroded by 12~px \\
\bottomrule
\end{tabular*}

\vspace{4pt}
\parbox{\tblwidth}{\footnotesize Only the settings that differed between the two models are listed; the shared ones (frozen VAE and text encoder, branch initialization, latent loss, optimizer, seeds, and the 30-step DDIM sampler) are given in Section~\ref{sec:diffusion}. $M$: leaf mask. Trained: all weights of the U-Net were fine-tuned.}
\end{table*}

\paragraph{Training Objectives.}
Three training objectives were compared: the latent noise-prediction loss alone, and the same loss supplemented with either RGB or CIELAB~\citep{iso2019cielab} reconstruction terms. CIELAB (Lab) describes a color by its lightness ($L$) and two chroma coordinates, green to red ($a$) and blue to yellow ($b$), so lightness and color can be weighted separately. The latent is eight times smaller than the image in each dimension, so small lesions and disease spots occupy only a few latent pixels; the RGB and Lab terms were therefore computed in image space, on the decoded window, to test whether this finer supervision improves these details.
\par
The latent loss, included in all three objectives, is the noise-prediction loss of Stable Diffusion:
\begin{equation}
\mathcal{L}_{\mathrm{latent}} = \mathbb{E}_{\mathbf{z}_0,\boldsymbol{\epsilon},t}\big[\lVert \hat{\boldsymbol{\epsilon}} - \boldsymbol{\epsilon} \rVert^2\big],
\label{eq:latent}
\end{equation}
where $\mathbf{z}_0$ is the latent of the target window, $\boldsymbol{\epsilon} \sim \mathcal{N}(\mathbf{0}, \mathbf{I})$ is the noise added to it at timestep $t$, and $\hat{\boldsymbol{\epsilon}}$ is the U-Net's prediction of that noise.
\par
The RGB and Lab terms compared the window decoded from the model's prediction with the target window over the leaf mask $M$, the pixels of the edited leaf. The latent + RGB objective added the squared RGB error. The latent + Lab objective added three terms, so that each could be weighted independently: a lightness term $\mathcal{L}_L$, the error in $L$; a mean-chroma term $\mathcal{L}_{\mathrm{cast}}$, the error in the mean chroma of the leaf, that is, its overall tint; and a chroma-pattern term $\mathcal{L}_{\mathrm{struct}}$, the error in the deviations from that mean, that is, the color pattern inside the leaf, which carries the lesions. Three settings fixed the weights of these terms: $\rho$, the combined contribution of the image-space terms relative to the latent loss; $\theta$, the fraction of that contribution assigned to the two chroma terms, with the remaining $1-\theta$ assigned to lightness; and $\kappa$, the weight of the chroma-pattern term relative to that of the mean-chroma term. The RGB objective used $\rho$ alone. Both objectives and their weights are defined in Appendix~\ref{app:objectives}.

\paragraph{Training Configuration.}
The VAE and the text encoder of Stable Diffusion were kept frozen in both models. Training used a batch size of 8 and the AdamW optimizer~\citep{loshchilov2017decoupled}, with the learning rate warmed up linearly over the first 500 steps and then held constant, and gradients clipped to a norm of 1.0. The settings that differed between the two models, such as the number of steps and the learning rates, are listed in Table~\ref{tbl:diffusion-settings}. Each variant was trained with three random seeds (123, 456, and 789), and all training was run on an NVIDIA H200 GPU (140~GB) at the Holland Computing Center (HCC) of the University of Nebraska-Lincoln.

\subsubsection{Intrinsic Decomposition}\label{sec:intrinsic}

\begin{figure}[pos=t] 
        \centering
        \includegraphics[width=\columnwidth]{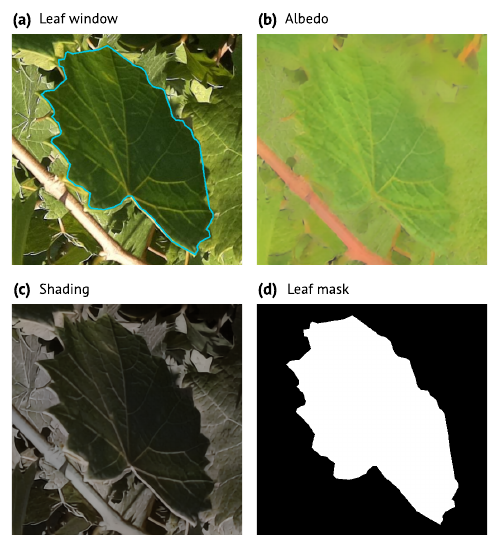}
        \caption{Intrinsic decomposition of a leaf window and the ControlNet condition. (a) Leaf window from training camera NP4 (August 13, 2024), with the leaf to be edited outlined in cyan. (b) Albedo, the surface reflectance. (c) Shading, the color and intensity of the light at each pixel. (d) Leaf mask $M$. Panels (b) to (d) form the ControlNet condition and are shown as passed to ControlNet. The leaf is in shade: its shading is darker than that of the surrounding leaves, while its albedo is similar.}
        \label{fig:intrinsic}
\end{figure}

An edited leaf, whether a PlantVillage leaf pasted over a healthy leaf or a healthy leaf redrawn as diseased, can differ in color and lighting from the canopy around it, so that it looks out of place in the window. Each window was therefore separated into its albedo (the reflectance of the surfaces) and its shading (the light falling on them), so that color and lighting were described separately. The two maps were provided to most variants of both models through a ControlNet branch, called the intrinsic branch (Tables~\ref{tbl:harm-ablations} and \ref{tbl:trans-ablations}), so that the models could match the edited leaf to the color and lighting of its surroundings.
\par
Specifically, the albedo and shading were estimated with the intrinsic decomposition method proposed by \citet{careaga2024colorful}, using its released pretrained weights without fine-tuning. This method models an RGB image $\mathbf{I}$ as
\begin{equation}
\mathbf{I} = \mathbf{A} \odot \mathbf{S} + \mathbf{R},
\label{eq:intrinsic}
\end{equation}
where $\mathbf{A}$ is the albedo, representing the surface reflectance; $\mathbf{S}$ is the diffuse shading, representing the color and intensity of the light at each pixel; $\mathbf{R}$ is a residual for non-diffuse effects such as specular highlights; and $\odot$ denotes element-wise multiplication. Only $\mathbf{A}$ and $\mathbf{S}$ were used in this study.
\par
Before being passed to ControlNet, the albedo was gamma-encoded from linear RGB to approximately sRGB, and the shading was compressed by $\mathbf{S}/(\mathbf{S}+1)$. Both were then mapped to $[-1,1]$ and concatenated with the leaf mask $M$ into a seven-channel condition (Fig.~\ref{fig:intrinsic}).

\subsubsection{Harmonization Model}\label{sec:harmonization}

\begin{figure*}[pos=t] 
        \centering
        \includegraphics[width=\textwidth]{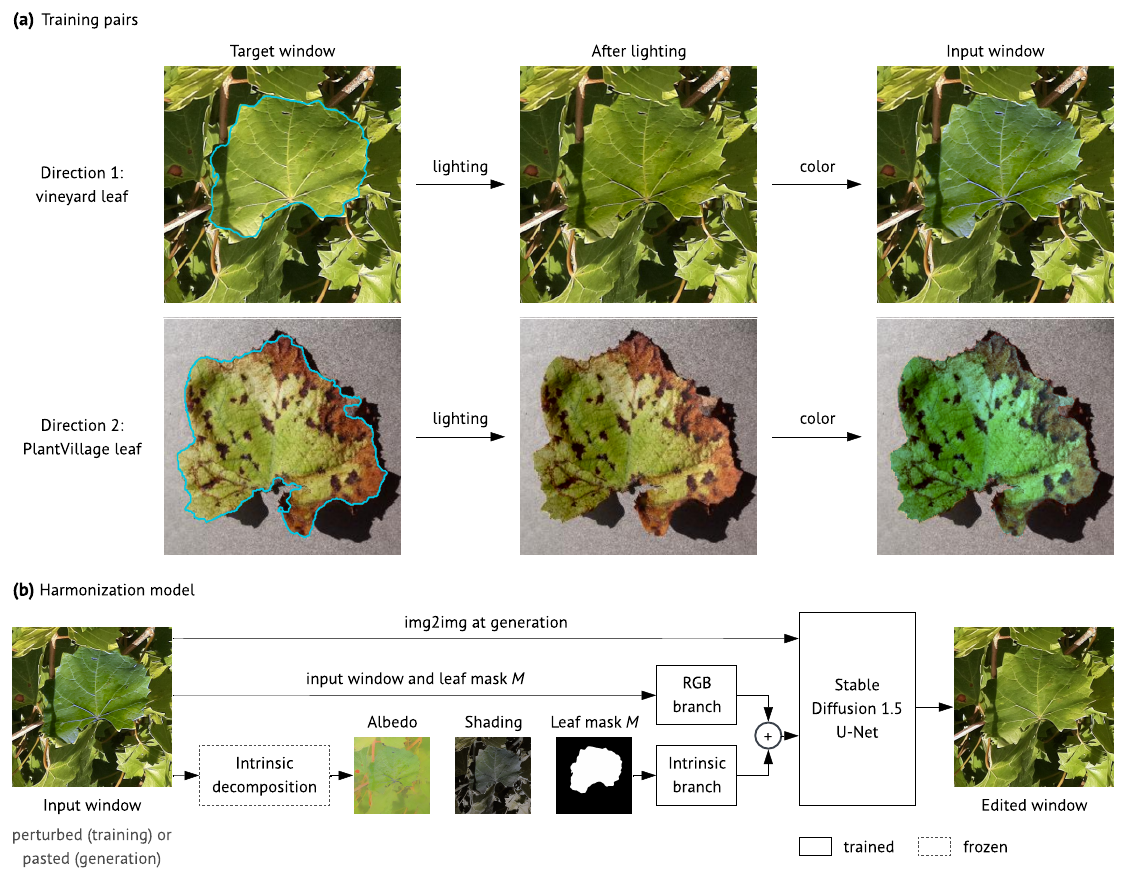}
        \caption{The harmonization model and its training pairs. (a) Training pairs in two directions, from a vineyard leaf (training camera NP4, July 29, 2024) and a diseased PlantVillage leaf. The leaf of the target window, outlined in cyan, is changed in lighting and then in color to give the input window. (b) The harmonization model, shown with the reference configuration editing the input window of direction 1 at $s = 0.65$, the strength used at generation; compare the edited window with the target window of direction 1 in (a).}
        \label{fig:harmonization}
\end{figure*}

The harmonization model conditioned the Stable Diffusion U-Net through two ControlNet branches (Fig.~\ref{fig:harmonization}). The first branch, hereafter the RGB branch, received the input leaf window concatenated with its binary leaf mask $M$, a four-channel condition. The second branch, the intrinsic branch, received the seven-channel condition of Section~\ref{sec:intrinsic}, computed from the same input window. Its albedo and shading were kept over the whole window, including the leaf, so that the model could compare the leaf with its surroundings: where the leaf's shading departs from that of the neighboring leaves (Fig.~\ref{fig:intrinsic}), its lighting does not match the canopy and has to be corrected, while its albedo carries the lesions that have to be kept. At each denoising step, the residual features produced by the two branches were summed and supplied to the corresponding U-Net layers.
\par
\paragraph{Training Pairs.}
A leaf window with a pasted leaf has no harmonized counterpart to learn from, so the harmonization model was trained on a self-supervised reconstruction task, a strategy also used in image harmonization~\citep{cong2020dovenet, tsai2017deep} and in diffusion-based image editing and composition~\citep{yang2023paint, zhang2023controlcom, zhang2023paste}. A training pair was made by perturbing the lighting and color of the leaf in a leaf window and using the original leaf window as the target. The model thus learned to restore the original window, that is, to bring the leaf's lighting and color back in line with its surroundings while preserving its structure and disease symptoms. The albedo and shading were computed from the perturbed input window rather than from the target, because at generation there is no target to compute them from.
\par
Pairs were made in two directions from two kinds of leaf window: vineyard windows, cut around the unlabeled leaf masks (Section~\ref{sec:leaf-annotation}), and PlantVillage windows, made from the PlantVillage photos (Section~\ref{sec:plantvillage}). In the first direction, a leaf from a vineyard window was perturbed to look like a PlantVillage leaf, which mimics generation, where a PlantVillage leaf sits in a vineyard window. In the second, a leaf from a PlantVillage window was perturbed to look like a vineyard leaf. This direction was added because most vineyard leaves were healthy and the spots on the diseased ones were often small or faint, so a model trained on vineyard targets alone could learn to smooth lesions away. With PlantVillage leaves, including diseased ones, among the targets, the model was trained to keep lesions while changing the lighting.
\par
Each leaf was perturbed in two steps, both applied only inside the leaf mask, so that the unchanged background showed the model which lighting the leaf should have. Both steps used a donor, a training leaf drawn at random from the other kind of window: a PlantVillage leaf for a vineyard leaf, and a vineyard leaf for a PlantVillage leaf. First, the lighting was changed on the Lab lightness channel alone, leaving the color channels untouched: the leaf's own lighting pattern (the low-frequency variation of its lightness) was removed, the donor's lighting pattern was added, and the leaf's mean lightness was moved toward that of the donor. Second, the color was changed by scaling the leaf's red, green, and blue channels in linear RGB by separate factors, which moved its mean color toward the donor's while keeping its mean brightness. Because each channel was scaled by the same factor at every pixel, this changed the overall tint of the leaf but kept the relative color differences between lesions and healthy tissue. PlantVillage donors were healthy, so that a leaf was never shifted toward the color of a lesion.
\par
The size of the change in each pair, measured as the mean absolute pixel difference between the input and target leaves, was set to one of three levels: none (12.5\% of pairs), moderate (43.75\%), or strong (43.75\%). The unchanged pairs taught the model to leave a leaf as it is when it already matches its surroundings. Each vineyard window yielded six pairs and each PlantVillage window two, so that the two directions contributed about equally. The windows were divided into training and validation sets, with windows from the same image, and PlantVillage photos of the same physical leaf, kept in the same set. This gave 13,766 training pairs from 1,187 vineyard and 3,322 PlantVillage windows, and 2,426 validation pairs from 209 vineyard and 586 PlantVillage windows.
\par
\paragraph{Training Configuration.}
Both branches were initialized from the U-Net's encoder weights and trained together. The text prompt was left empty, so classifier-free guidance~\citep{ho2022classifier} was not used. The model was first trained in a reference configuration, in which the U-Net was fully fine-tuned, both branches received the inputs described above, and training used the latent loss alone (Eq.~\ref{eq:latent}) for 40,000 steps, with learning rates of $1 \times 10^{-5}$ for the ControlNet branches and $2 \times 10^{-6}$ for the U-Net. The weights from the final step were used for generation.
\par

\begin{table}[width=\linewidth,cols=4,pos=t]
\caption{Variants of the harmonization model. Each variant differs from its parent configuration in one setting, shown in bold.}\label{tbl:harm-ablations}
\footnotesize
\begin{tabular*}{\tblwidth}{@{} LLLR@{}}
\toprule
U-Net & Objective & Intrinsic input & $n$ \\
\midrule
\multicolumn{4}{@{}l}{\textit{Reference configuration}} \\
fine-tuned & latent & full & 1 \\
\addlinespace
\multicolumn{4}{@{}l}{\textit{Changed from the reference}} \\
fine-tuned & \textbf{latent + Lab}$^{a}$ & full & 4 \\
\textbf{frozen} & latent & full & 1 \\
\addlinespace
\multicolumn{4}{@{}l}{\textit{Changed from the frozen-U-Net variant}} \\
frozen & \textbf{latent + Lab}$^{a}$ & full & 10 \\
frozen & \textbf{latent + RGB}$^{a}$ & full & 4 \\
frozen & latent & \begin{tabular}[t]{@{}l@{}}\textbf{none, albedo,}\\ \textbf{shading, masked}\end{tabular} & 4 \\
\addlinespace
\multicolumn{4}{@{}l}{\textit{Changed from the variant without the intrinsic branch}} \\
frozen & \textbf{latent + Lab}$^{a}$ & none & 10 \\
\midrule
Total & & & 34 \\
\bottomrule
\end{tabular*}

\vspace{4pt}
\parbox{\tblwidth}{\footnotesize $n$: number of variants. Fine-tuned: all U-Net weights trained. Full: the albedo and shading of the whole window (Section~\ref{sec:intrinsic}). None: no intrinsic branch. Albedo or shading: that map alone, with the other set to zero. Masked: both maps set to zero inside the leaf. In the albedo, shading, and masked variants, the intrinsic branch still received the leaf mask $M$.
$^{a}$Weights set by Eq.~\ref{eq:weights}, with $\rho \in \{0.03, 0.10, 0.30, 1.00\}$ for both objectives and, for Lab, $\theta \in \{0, 0.5, 1\}$ and $\kappa \in \{1, 4, 16\}$; the combinations trained are listed in Table~\ref{tbl:S1}.}
\end{table}

\paragraph{Ablations.}
Each ablation changed one setting of its parent configuration (Table~\ref{tbl:harm-ablations}). From the reference configuration, four variants replaced the latent loss with latent + Lab objectives, and a fifth froze the U-Net to assess the contribution of fine-tuning it. This frozen-U-Net variant was the parent of the next three groups. Its objective was varied over ten latent + Lab and four latent + RGB weight settings (Table~\ref{tbl:S1}). Four further variants kept its latent loss and changed the input to the intrinsic branch to test the contribution of the intrinsic condition: no intrinsic branch, which left only the RGB branch; albedo only; shading only; and both maps masked inside the leaf. The last three kept the seven-channel input, including the leaf-mask channel. Finally, the ten latent + Lab settings were repeated from the frozen-U-Net variant without the intrinsic branch, to test whether the effect of the Lab objective depended on it.
\paragraph{Generation.}
At generation, a PlantVillage leaf was pasted over a healthy leaf in a vineyard window. The PlantVillage leaf was scaled to match the area of the healthy leaf's mask, rotated so that the principal axes of the two masks were aligned, and moved so that their centroids coincided. Its own shape and proportions were kept, so it did not necessarily cover the healthy leaf exactly. Both conditions were computed from this pasted window, which was then edited with img2img (Section~\ref{sec:diffusion}) at $s = 0.65$, and the edited leaf was put back into its tile.
\par
\paragraph{Model Selection.}
The reference configuration and its ablations gave 34 variants, from which those used to synthesize diseased tiles for classifier training were chosen. A suitable variant had to match the lighting and color of the pasted leaf to the surrounding canopy while keeping the leaf's lesions and disease spots. These two goals, harmonization and lesion preservation, could conflict, because lesions are themselves local differences in color and lightness within the leaf: while matching the pasted leaf to the canopy, some variants also evened out these differences and washed out its lesions. Each variant was therefore scored on both, and the variants were chosen with a Pareto-front rule.
\par
Lesion preservation was scored by $R_{\mathrm{pres}}$ and harmonization by $R_{\mathrm{harm}}$, both defined for this study (Appendix~\ref{app:scores}). The score $R_{\mathrm{pres}}$ measured whether a lesion kept its color contrast against the healthy tissue of the same leaf: it is the distance in mean chroma between the lesion and the healthy pixels of the leaf after editing, divided by the same distance before editing. It is 1 when the contrast is fully preserved and 0 when the lesion takes on the color of the healthy tissue. It was measured on the 12 held-out diseased PlantVillage leaves (Section~\ref{sec:plantvillage}), the diseased PlantVillage leaves with the largest color variation within the leaf, which were pasted into 48 windows and edited at $s = 0.65$ by the three seed models of every variant, giving 144 edited windows per variant. The score $R_{\mathrm{harm}}$ measured how much of the leaf's color error the model removed: it is the fraction of the input leaf's distance from the target leaf in mean chroma that the edit removed. It is 1 when the error is fully removed, 0 when none is removed, and negative when the edit moves the leaf further from the target. It was measured on 1,096 validation pairs of the first direction, for which the original window served as the target.
\par
A variant was on the Pareto front~\citep{miettinen1999nonlinear} if no other variant scored at least as high on both $R_{\mathrm{pres}}$ and $R_{\mathrm{harm}}$ and higher on at least one of them. The front thus kept every variant whose balance between the two goals could not be improved on by another variant, without weighting one score against the other. Front variants that did not score higher than the reference configuration on both $R_{\mathrm{pres}}$ and $R_{\mathrm{harm}}$ were then dropped, so that each chosen variant improved on the reference in both respects. Of the remaining variants, the one with the highest $R_{\mathrm{pres}}$ and the one with the highest $R_{\mathrm{harm}}$ were used for synthesis, hereafter P (preservation) and H (harmonization).

\subsubsection{In-Place Translation Model}\label{sec:translation}

\begin{figure*}[pos=t] 
        \centering
        \includegraphics[width=\textwidth]{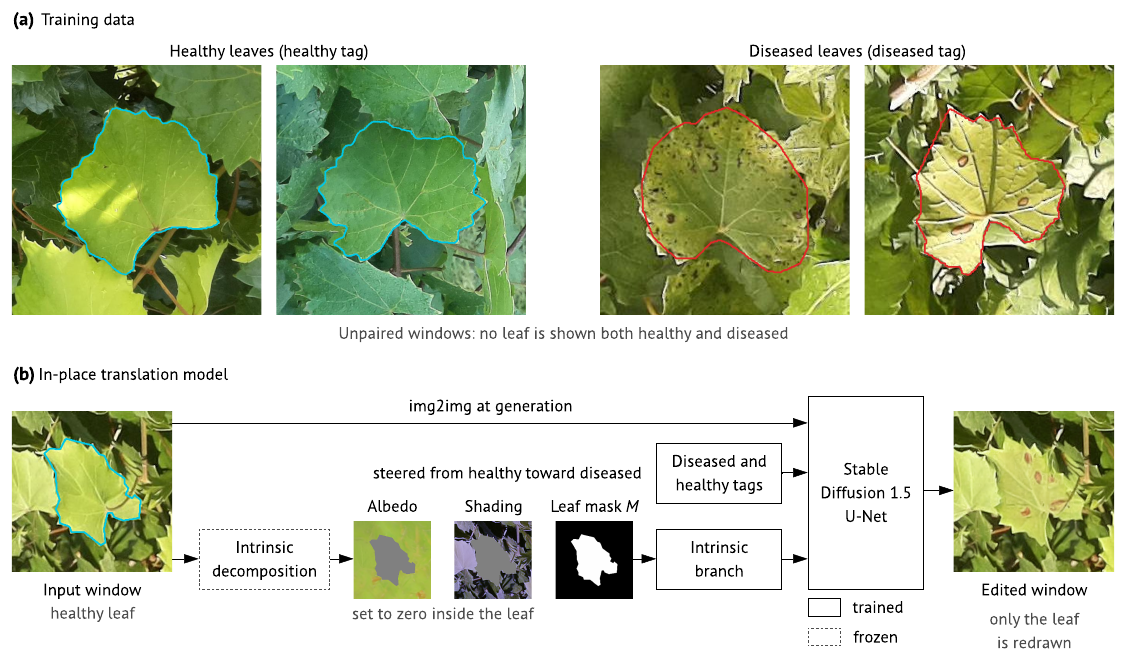}
        \caption{The in-place translation model and its training data. (a) Training windows under the two tags: two healthy leaves outlined in cyan (left, training camera NP2, July 26, 2024; right, training camera NP4, August 3, 2024) and two diseased leaves outlined in red (left, training camera A27P17, August 9, 2024; right, training camera NP2, August 14, 2024). (b) The in-place translation model, shown with the reference configuration converting a healthy leaf (training camera NP2, August 14, 2024) at $s = 0.85$ and $w = 7$, the settings used at generation.}
        \label{fig:in-place-translation}
\end{figure*}

The in-place translation model conditioned the Stable Diffusion U-Net through one ControlNet branch and a class tag (Fig.~\ref{fig:in-place-translation}). The branch, an intrinsic branch as in the harmonization model, received the seven-channel condition of Section~\ref{sec:intrinsic}, computed from the input window. Unlike in the harmonization model, its albedo and shading were set to zero inside the leaf mask $M$, leaving only the leaf's outline, so the branch did not pass the leaf's appearance to the model. The class tag, a learned embedding, specified whether the leaf was to be drawn as diseased or healthy. Each of the two tags was a $77 \times 768$ class embedding, the shape of the text encoder's output, supplied to the U-Net in place of the encoded text prompt.
\par
\paragraph{Training Data.}
No pairs showing the same leaf both healthy and diseased were available, so the in-place translation model was trained by class-conditioned denoising on unpaired windows, as in diffusion models conditioned on class labels~\citep{dhariwal2021diffusion} and in diffusion-based editing between healthy and diseased medical images~\citep{sanchez2022healthy, siddiqui2025latent}. Diffusion models trained without paired data have also been used to translate images between domains~\citep{su2022dual} and to add lesions to healthy scans~\citep{alaya2024mededit}.
\par
For each labeled leaf mask (Section~\ref{sec:leaf-annotation}), a leaf window was cut around the leaf and given the leaf's label, diseased or healthy. During training, the latent of each window was noised, and the model, conditioned through the intrinsic branch and on the class tag of the window's label, learned to predict the added noise, thereby learning the appearance of both healthy and diseased vineyard leaves under their tags.
\par
The 1,504 windows were split by source image, with all the leaves of an image on the same side and about 15\% of the images, stratified by camera and by whether they held a diseased leaf, held out for validation. This gave 1,271 training windows, 908 healthy and 363 diseased, and 233 validation windows, 166 healthy and 67 diseased. The 166 healthy validation windows were also used for model selection.
\par
\paragraph{Training Configuration.}
As in the harmonization model, the intrinsic branch was initialized from the U-Net's encoder weights. The two class embeddings were initialized from the text encoder's output for the empty prompt. On one training step in six, the class embedding was replaced by this empty-prompt output, as in training for classifier-free guidance~\citep{ho2022classifier}. Each batch held equal numbers of healthy and diseased windows, because the diseased windows were fewer. The model was first trained in a reference configuration, in which the U-Net, the intrinsic branch, and the class embeddings were trained together, the branch received the masked condition described above, and training used the latent loss alone (Eq.~\ref{eq:latent}) for 20,000 steps, with learning rates of $1 \times 10^{-5}$ for the U-Net and the branch and $5 \times 10^{-4}$ for the class embeddings. An exponential moving average (EMA) of the trained weights, with a decay of 0.9999, was kept during training, and the EMA weights at the final step were used for generation.

\begin{table}[width=\linewidth,cols=4,pos=t]
\caption{Variants of the in-place translation model. Each variant differs from its parent configuration in one setting, shown in bold.}\label{tbl:trans-ablations}
\footnotesize
\begin{tabular*}{\tblwidth}{@{} LLLR@{}}
\toprule
U-Net & Objective & Intrinsic input & $n$ \\
\midrule
\multicolumn{4}{@{}l}{\textit{Reference configuration}} \\
fine-tuned & latent & masked & 1 \\
\addlinespace
\multicolumn{4}{@{}l}{\textit{Changed from the reference}} \\
fine-tuned & \textbf{latent + Lab}$^{a}$ & masked & 8 \\
\textbf{frozen} & latent & masked & 1 \\
fine-tuned & latent & \begin{tabular}[t]{@{}l@{}}\textbf{full,}\\ \textbf{shading masked,}\\ \textbf{mask only,}\\ \textbf{none}\end{tabular} & 4 \\
\addlinespace
\multicolumn{4}{@{}l}{\textit{Changed from the frozen-U-Net variant}} \\
frozen & latent & \textbf{none} & 1 \\
\midrule
Total & & & 15 \\
\bottomrule
\end{tabular*}

\vspace{4pt}
\parbox{\tblwidth}{\footnotesize $n$: number of variants. Fine-tuned: all U-Net weights trained. Masked: the albedo and shading set to zero inside the leaf; full: both maps over the whole window; shading masked: only the shading set to zero inside the leaf; mask only: both maps set to zero over the whole window; none: no intrinsic branch.
$^{a}$Weights set by Eq.~\ref{eq:weights}, with $\rho \in \{0.10, 0.30, 1.00\}$, $\theta \in \{0.5, 1\}$, and $\kappa \in \{1, 4, 16\}$; the eight combinations trained are listed in Table~\ref{tbl:S2}.}
\end{table}

\paragraph{Ablations.}
As for the harmonization model, each ablation changed one setting of its parent configuration, giving 14 variants besides the reference configuration (Table~\ref{tbl:trans-ablations}). From the reference configuration, eight variants replaced the latent loss with latent + Lab objectives, whose settings changed one weight at a time so that the effects of $\rho$, $\theta$, and $\kappa$ could be compared, and a ninth froze the U-Net to assess the contribution of fine-tuning it. Four further variants changed the input to the intrinsic branch. Two gave the model the leaf's own intrinsic information, either both maps over the whole window or the albedo over the whole window with the shading set to zero inside the leaf, to test whether it could still draw disease spots and lesions from this input and whether the converted leaf looked more realistic than in the reference configuration. The other two withheld this information, with either the leaf mask alone or no intrinsic branch. The last variant removed the intrinsic branch from the frozen-U-Net variant, so that only the two class embeddings were trained and the contribution of the branch could be measured with the U-Net both fine-tuned and frozen.
\paragraph{Generation.}
At generation, the leaf window around each leaf marked by the healthy-leaf masks (Section~\ref{sec:leaf-annotation}) was converted with img2img (Section~\ref{sec:diffusion}) at $s = 0.85$ under the diseased tag. The noise prediction was steered from the healthy tag toward the diseased tag by classifier-free guidance~\citep{ho2022classifier}, with the healthy tag in place of the usual unconditional input:
\begin{equation}
\hat{\boldsymbol{\epsilon}}_{w} = \hat{\boldsymbol{\epsilon}}(\mathbf{z}_t, \mathbf{e}_{\mathrm{h}}) + w\,\big[\hat{\boldsymbol{\epsilon}}(\mathbf{z}_t, \mathbf{e}_{\mathrm{d}}) - \hat{\boldsymbol{\epsilon}}(\mathbf{z}_t, \mathbf{e}_{\mathrm{h}})\big],
\label{eq:cfg}
\end{equation}
where $\mathbf{z}_t$ is the noised latent at step $t$, $\mathbf{e}_{\mathrm{d}}$ and $\mathbf{e}_{\mathrm{h}}$ are the diseased and healthy class embeddings, and $w = 7$ is the guidance scale; $w = 1$ gives the prediction under the diseased tag alone, and a larger $w$ moves the leaf further from healthy. At each denoising step, the latent outside the leaf mask, eroded by 12~px, was reset to the input window's latent noised to that step~\citep{avrahami2023blended}, so that only the leaf was redrawn and its edge and surroundings were kept. The converted leaf was then put back into its tile.
\paragraph{Model Selection.}
The reference configuration and its ablations gave 15 variants, from which those used to synthesize diseased tiles for classifier training were chosen. A suitable variant had to turn a healthy leaf into one that looked diseased while keeping it looking like a real vineyard leaf. These two goals, disease generation and realism, could conflict, because drawing disease meant moving the leaf away from the input photograph: a variant that redrew the leaf freely could draw clear disease but produce leaves that did not look real, and one that held closely to the input kept the leaf realistic but hardly changed it. Each variant was therefore scored on both, and two variants were chosen, one favoring disease generation and one favoring realism.
\par
Disease generation was scored by $R_{\mathrm{dis}}$ and realism by $R_{\mathrm{real}}$, both measured on the healthy validation windows converted under the diseased tag with the settings used at generation (Appendix~\ref{app:trans-scores}). The score $R_{\mathrm{dis}}$ came from a classifier, hereafter the disease judge, that estimated whether a converted leaf looked diseased enough. The $R_{\mathrm{dis}}$ of a variant was the judge's output averaged over the 166 windows and then over the three seed models; it was used to rank the variants, not to estimate the fraction of diseased leaves. The score $R_{\mathrm{real}}$ came from a visual sorting: 50 of the 166 leaves, converted by the seed-123 model of every variant, were shown mixed across variants in random order without the names of the variants, and each was sorted as realistic or not. The $R_{\mathrm{real}}$ of a variant was the fraction of its leaves judged realistic.
\par
The Pareto-front rule of the harmonization model was first applied here as well. Once realism was read from the visual sorting, however, most variants had an $R_{\mathrm{real}}$ of 0.94 to 1.00, and their differences came down to one to three leaves. A Pareto front would count a one-leaf difference as one variant beating another, so the front was dropped. Instead, the variants were ranked by $R_{\mathrm{dis}}$ among those realistic enough for each pick. Because a suitable variant had to keep the leaves looking real, C (conversion), chosen to favor disease generation, was the variant with the highest $R_{\mathrm{dis}}$ among those with more than half of their leaves judged realistic, and R (realism), chosen to favor realism, was the one with the highest $R_{\mathrm{dis}}$ among those whose leaves were almost all judged realistic ($R_{\mathrm{real}} \geq 0.90$).

\subsection{Classifier}\label{sec:classifier}
A classifier assigned each tile to one of the three classes used in labeling (Section~\ref{sec:tile-annotation}): background, diseased, and healthy (Fig.~\ref{fig:overview}c). It had to be light enough to run on the Raspberry Pi 5 inside the camera, so that images could be classified on the camera itself. Because the labeled tiles of the 2024 season, hereafter the real tiles, numbered only 2,026 for training and validation, compared with 44,205 unlabeled tiles, the classifier's encoder was first pretrained on the unlabeled tiles as a masked autoencoder (MAE), which learns from images without labels, and was thus adapted to the domain it would work on later~\citep{he2022masked}. However, the original MAE was released for vision transformers no smaller than ViT-Base. In a test deployment during the 2026 season, the cameras ran an MAE-pretrained ViT-Base classifier. One operating cycle of the camera (waking from sleep, capturing and processing an image, transmitting the result, and returning to sleep) took about 11~min, of which about 9~min was spent processing the image. ConvNeXt V2~\citep{woo2023convnextv2} brings the same pretraining to convolutional networks as the fully convolutional masked autoencoder (FCMAE), and its Tiny variant nearly matches the accuracy of MAE ViT-Base on ImageNet-1K (83.0\% against 83.6\% top-1) with far fewer floating-point operations (36.5 against 184~GFLOPs per $640 \times 640$~px input), even fewer than YOLO11m (68.1~GFLOPs). ConvNeXt V2-Tiny was therefore used as the classifier, and its encoder was pretrained with FCMAE.
\par
To test whether synthetic tiles improved disease recognition when annotations were limited, classifiers were trained on real tiles alone or together with synthetic tiles from one of the four variants chosen in Sections~\ref{sec:harmonization} and \ref{sec:translation} (P, H, C, or R). These comparisons were repeated at five training budgets: 5, 10, 20, 40, and 62 annotated training images. At each of these training budgets, the classifiers used the same real training images and received the same number of optimizer updates.

\subsubsection{Encoder Pretraining}\label{sec:pretraining}
FCMAE trains an encoder together with a light decoder to reconstruct the masked patches of an image from the visible ones, and only the encoder is kept afterward. In this study, the encoder started from the FCMAE weights pretrained on ImageNet-1K and released by \citet{woo2023convnextv2}, and the decoder, which the release does not include, was initialized randomly. Both were then pretrained on the unlabeled tiles (Section~\ref{sec:tile-annotation}) at $640 \times 640$~px for 200 epochs, the first 10 of them warm-up, with a batch size of 512 and a learning rate of $3 \times 10^{-4}$. All other settings followed \citet{woo2023convnextv2}, and the encoder from the final epoch was used for the classifier. The classifier, hereafter the vineyard-pretrained classifier, consisted of the pretrained encoder and a linear head with three outputs, one per class.

\subsubsection{Training Budgets}\label{sec:budgets}
At the smallest training budget, one annotated image was taken from each of the five training cameras, and the real tiles cut from these five images were used to train a vineyard-pretrained classifier, hereafter Real-only. The leaves marked by the healthy-leaf masks on these images (Section~\ref{sec:leaf-annotation}) were then edited twice by each of the four variants (P, H, C, and R; Sections~\ref{sec:harmonization} and \ref{sec:translation}), yielding four sets of synthetic tiles generated from the same five images. Four additional classifiers were each trained on the real tiles together with one of these sets, hereafter Real+P, Real+H, Real+C, and Real+R. To evaluate whether copy-paste augmentation~\citep{ghiasi2021copypaste} alone sufficed, a sixth classifier, hereafter Real+Paste, was trained on the real tiles together with the pasted tiles, in which PlantVillage diseased leaves had been pasted over the healthy leaves, as in the input of P and H (Section~\ref{sec:harmonization}), but not harmonized, so that it differed from Real+P and Real+H only in the harmonization.
\par
\begin{figure}[pos=t] 
        \centering
        \includegraphics[width=\columnwidth]{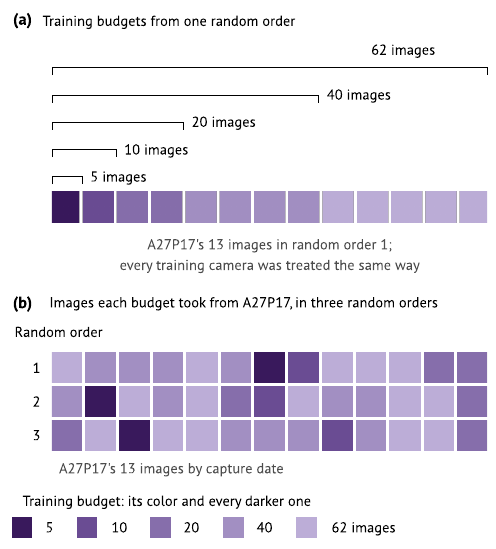}
        \caption{Formation of the training budgets. (a) The 13 images of training camera A27P17 in random order 1. For every training camera, the budgets of 5, 10, 20, and 40 images took the first one, two, four, and eight images of the order, and the full budget took all of them. (b) The same 13 images arranged from left to right by capture date, with one row for each of the three random orders. A square's color marks the budget in which its image was first included, from the darkest, 5 images, to the lightest, 62 images; a budget therefore consists of the images in its color and every darker one.}
        \label{fig:training-budgets}
\end{figure}

The larger budgets took 10, 20, and 40 images, and the full budget all 62 training images, with the same six classifiers trained at every budget. The images of each training camera were placed in a random order three times, and from each order, the budgets of 5, 10, 20, and 40 images took the first one, two, four, and eight images of every camera, so each budget contained all the images of the smaller ones (Fig.~\ref{fig:training-budgets}). With all 62 images used at the full budget, this gave 13 sets of training images (Table~\ref{tbl:budget-tiles}) and 78 vineyard-pretrained classifiers, 13 of them trained on real tiles alone. Finally, to test whether pretraining on the unlabeled tiles helped, a classifier whose encoder was taken directly from the ImageNet-1K weights (Section~\ref{sec:pretraining}), hereafter Real-only (ImageNet), was trained on the real tiles of each of the 13 sets and compared with Real-only. Each of the seven names thus covered 13 classifiers, one trained on each set of training images, and the 13 classifiers of a name are hereafter called a classifier family.

\begin{table*}[width=\textwidth,cols=7,pos=t]
\caption{Real and synthetic tiles for training at each training budget. At 5 to 40 images, each value is the mean over the three random orders, with the lowest and highest in parentheses.}\label{tbl:budget-tiles}
\footnotesize
\begin{tabular*}{\tblwidth}{@{} R@{\extracolsep{\fill}}RRRRRR@{}}
\toprule
\multicolumn{2}{@{}c}{Training budget} & \multicolumn{4}{c}{Real tiles} & Synthetic \\
\cmidrule(r){1-2}\cmidrule(l){3-6}
Images & Per camera & Background & Diseased & Healthy & Total & tiles$^{a}$ \\
\midrule
5  & 1      & 52.0 (45--62)    & 4.7 (2--7)   & 41.7 (30--51)    & 98.3 (84--115)   & 43.3 (28--58)    \\
10 & 2      & 100.3 (96--106)  & 9.7 (6--13)  & 69.7 (56--86)    & 179.7 (168--198) & 73.3 (54--88)    \\
20 & 4      & 199.0 (196--203) & 22.0 (18--30)& 144.3 (134--153) & 365.3 (360--374) & 132.7 (112--150) \\
40 & 8      & 392.7 (391--396) & 36.0 (28--45)& 323.0 (312--336) & 751.7 (747--755) & 310.0 (302--316) \\
62 & 12--13 & 605              & 56           & 496              & 1,157            & 488              \\
\bottomrule
\end{tabular*}

\vspace{4pt}
\parbox{\tblwidth}{\footnotesize $^{a}$The same number for each of P, H, C, and R, and for the pasted tiles of Real+Paste: all were made from the same real tiles of the budget, each real tile with a healthy-leaf mask was edited twice, and all were labeled diseased.}
\end{table*}

\subsubsection{Classifier Training}
All classifiers were trained with the same configuration: the encoder and the linear head were fine-tuned together for 600 steps with AdamW and a cross-entropy loss with label smoothing~\citep{szegedy2016rethinking} of 0.1, at a learning rate of $5 \times 10^{-4}$ with linear warm-up over the first 75 steps and cosine decay to $10^{-6}$. Each step used a batch of 256 tiles drawn at random, with replacement, from the real tiles of the training budget; for a classifier with synthetic or pasted tiles, 64 of the 256, a quarter of the batch, were drawn from that set instead. Each classifier was trained five times with different random seeds (123, 456, 789, 321, and 654), and each of these runs was evaluated at its final step rather than at the step with the best validation score, so that every classifier received the same number of updates.
\par
During training, each tile was randomly resized and cropped, the crop covering 50\%--100\% of its area, and was then augmented with RandAugment~\citep{cubuk2020randaugment} at magnitude 9 and with random erasing~\citep{zhong2020random} at a probability of 0.25. The input size was $640 \times 640$~px, and the stochastic-depth rate~\citep{huang2016deep} was 0.1. These settings follow the fine-tuning recipe of \citet{he2022masked}, with two exceptions: the crop covered at least half of each tile rather than 8\%, because the diseased label of a tile could rest on a single small lesion that a smaller crop would cut out, and mixup~\citep{zhang2017mixup} and CutMix~\citep{yun2019cutmix} were not used.

\subsubsection{Evaluation}\label{sec:evaluation}
Each run of the 91 classifiers was evaluated both on the real tiles of the three validation cameras and on the 500 test tiles of the 2026 season (Section~\ref{sec:tile-annotation}). The primary performance metric was macro-F1, the unweighted mean of the F1 scores of the three classes. The F1 score of a class is the harmonic mean of its precision and recall. The F1 score of the diseased class was reported beside macro-F1 because diseased is the class of interest. At each training budget of 5 to 40 images, the scores of each classifier family were averaged over its 15 runs, from the three random orders and five seeds; at the full budget, they were averaged over the five seeds.
\par
The names defined in Sections~\ref{sec:diffusion} and \ref{sec:classifier} are listed in Table~\ref{tbl:names} and are used throughout Section~\ref{sec:results}.

\section{Results and Discussion}\label{sec:results}

\begin{table}[width=\linewidth,cols=3,pos=t]
\caption{Names of the tiles, diffusion model variants, selection scores, and classifiers used in this study, with the section that defines each.}\label{tbl:names}
\footnotesize
\renewcommand{\arraystretch}{1.25}
\begin{tabular*}{\tblwidth}{@{} >{\raggedright\arraybackslash}p{64pt} >{\raggedright\arraybackslash}p{140pt} @{\extracolsep{\fill}} >{\raggedright\arraybackslash}p{30pt} @{}}
\toprule
Name & Meaning & Section \\
\midrule
\multicolumn{3}{@{}l}{\textit{Tiles}} \\
Real tiles & Labeled tiles of the 2024 season & \ref{sec:classifier} \\
Synthetic tile & Tile whose healthy leaves were edited by P, H, C, or R; labeled diseased & \ref{sec:diffusion} \\
Pasted tile & Tile with PlantVillage diseased leaves pasted over its healthy leaves, not harmonized & \ref{sec:budgets} \\
\addlinespace
\multicolumn{3}{@{}l}{\textit{Diffusion model variants}} \\
Reference configuration & The first configuration trained for each model; the parent of its ablations & \ref{sec:harmonization},\newline \ref{sec:translation} \\
P, H & Harmonization variants on the Pareto front that scored higher than the reference configuration on both scores: P with the higher $R_{\mathrm{pres}}$, H with the higher $R_{\mathrm{harm}}$ & \ref{sec:harmonization} \\
C, R & Translation variants with the highest $R_{\mathrm{dis}}$ among those with $R_{\mathrm{real}} > 0.5$ and with $R_{\mathrm{real}} \geq 0.90$ & \ref{sec:translation} \\
\addlinespace
\multicolumn{3}{@{}l}{\textit{Selection scores}} \\
$R_{\mathrm{pres}}$ & Lesion preservation (Eq.~\ref{eq:rpres}) & \ref{sec:harmonization} \\
$R_{\mathrm{harm}}$ & Harmonization (Eq.~\ref{eq:rharm}) & \ref{sec:harmonization} \\
$R_{\mathrm{dis}}$ & Disease generation, scored by the disease judge & \ref{sec:translation} \\
$R_{\mathrm{real}}$ & Realism: fraction of converted leaves sorted as realistic & \ref{sec:translation} \\
\addlinespace
\multicolumn{3}{@{}l}{\textit{Classifiers}} \\
Training budget & Number of annotated training images: 5, 10, 20, 40, or 62 & \ref{sec:classifier} \\
Real-only & Trained on real tiles alone & \ref{sec:budgets} \\
Real+P, +H, +C, +R & Trained on real tiles and the synthetic tiles of P, H, C, or R & \ref{sec:budgets} \\
Real+Paste & Trained on real tiles and pasted tiles & \ref{sec:budgets} \\
Real-only (ImageNet) & As Real-only, with its encoder taken from the ImageNet-1K weights & \ref{sec:budgets} \\
Classifier family & The 13 classifiers of one name, one per set of training images & \ref{sec:budgets} \\
\bottomrule
\end{tabular*}

\vspace{4pt}
\parbox{\tblwidth}{\footnotesize All classifiers except Real-only (ImageNet) used the encoder pretrained on the unlabeled tiles (Section~\ref{sec:pretraining}).}
\end{table}

\subsection{Selection of the Diffusion Model Variants}

This section reports how the training configurations of each diffusion model affected the balance between its two selection scores, and which four variants were selected for synthesis: P and H of the harmonization model, and C and R of the in-place translation model (Table~\ref{tbl:picks}). The scores are defined in Sections~\ref{sec:harmonization} and \ref{sec:translation} and listed in Table~\ref{tbl:names}; a higher value is better for all four.

\begin{table*}[width=\textwidth,cols=9,pos=t]
\caption{The four variants used to synthesize diseased tiles, with the reference configuration of each model.}\label{tbl:picks}
\footnotesize
\begin{tabular*}{\tblwidth}{@{} LLLRRRLRR@{}}
\toprule
Variant & U-Net & Objective & $\rho$ & $\theta$ & $\kappa$ & Intrinsic input & \multicolumn{2}{c}{Scores} \\
\midrule
\multicolumn{7}{@{}l}{\textit{Harmonization model, 40,000 steps}} & $R_{\mathrm{pres}}$ & $R_{\mathrm{harm}}$ \\
Reference & fine-tuned & latent & -- & -- & -- & full & 0.766 & 0.525 \\
P & frozen & latent + Lab & 0.30 & 1 & 4 & full & 0.867 & 0.548 \\
H & fine-tuned & latent + Lab & 0.30 & 1 & 16 & full & 0.782 & 0.656 \\
\addlinespace
\multicolumn{7}{@{}l}{\textit{In-place translation model, 20,000 steps, EMA weights}} & $R_{\mathrm{real}}$ & $R_{\mathrm{dis}}$ \\
Reference & fine-tuned & latent & -- & -- & -- & masked & 0.98 & 0.298 \\
C & fine-tuned & latent & -- & -- & -- & none & 0.82 & 0.708 \\
R & frozen & latent & -- & -- & -- & masked & 1.00 & 0.488 \\
\bottomrule
\end{tabular*}

\vspace{4pt}
\parbox{\tblwidth}{\footnotesize Scores are three-seed means, except $R_{\mathrm{real}}$, which was sorted on 50 leaves converted by the seed-123 model; the seed-123 model of each selected variant was used to synthesize the training tiles. All variants, with their seed ranges, are in Tables~\ref{tbl:S1} and \ref{tbl:S2}.}
\end{table*}

\subsubsection{Harmonization Model}\label{sec:res-harmonization}
\begin{figure}[pos=t]
        \centering
        \includegraphics[width=\columnwidth]{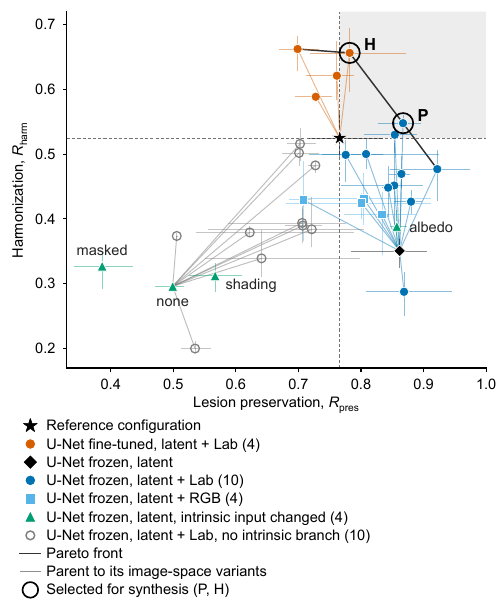}
        \caption{Selection of the harmonization variants. Each point is the three-seed mean of one of the 34 variants, plotted by lesion preservation ($R_{\mathrm{pres}}$) and harmonization ($R_{\mathrm{harm}}$); bars span the lowest to the highest seed. Dashed lines: the scores of the reference configuration; shaded region: higher than the reference on both scores. The solid line joins the four variants on the Pareto front; circled: P and H, the two front variants inside the shaded region. Text labels: the intrinsic input of the four variants that changed it. Thin lines join each parent configuration to the variants that added image-space terms to it. Markers follow the groups of Table~\ref{tbl:harm-ablations}.}
        \label{fig:harm-front}
\end{figure}

\begin{figure*}[pos=t]
        \centering
        \includegraphics[width=\textwidth]{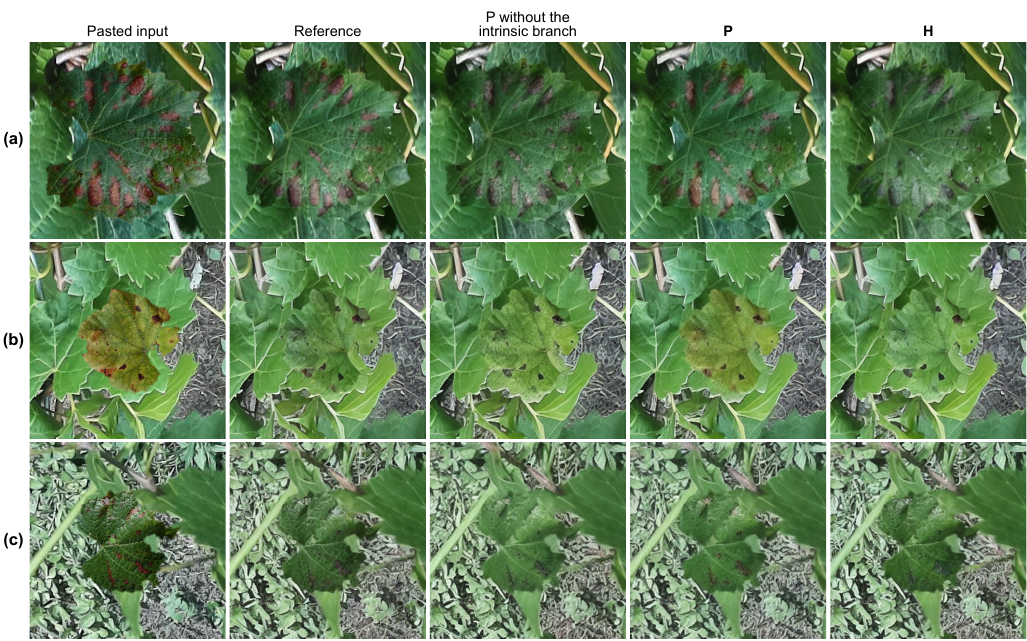}
        \caption{Examples of leaves edited by the harmonization variants. In each row, a diseased PlantVillage leaf from the training set of the harmonization model was pasted over a healthy leaf of a training window and edited at $s = 0.65$ by the seed-123 model of each variant. Rows: (a) training camera NP4, July 25, 2024; (b) training camera A27P17, July 7, 2024; (c) training camera A27P16, July 26, 2024. Columns: the pasted window before editing, then the same window edited by the reference configuration, by P without the intrinsic branch, by P, and by H. Each leaf was pasted alone for this figure, whereas at generation every healthy leaf of a tile was edited. P without the intrinsic branch: the variant with the objective and loss weights of P but no intrinsic branch. Images are crops of the windows around the leaf. The rows were chosen to illustrate the differences between the variants, and individual leaves can differ from the mean scores in Table~\ref{tbl:S1}.}
        \label{fig:harm-examples}
\end{figure*}

The 34 variants of the harmonization model were compared by their two scores (Fig.~\ref{fig:harm-front}; Table~\ref{tbl:S1}). The reference configuration scored 0.766 on $R_{\mathrm{pres}}$ and 0.525 on $R_{\mathrm{harm}}$. The ablations changed three of its settings: the U-Net, the objective, and the intrinsic input (Table~\ref{tbl:harm-ablations}). Each affected the balance between the two scores differently. Freezing the U-Net (diamond in Fig.~\ref{fig:harm-front}) shifted the balance toward lesion preservation ($R_{\mathrm{pres}} = 0.862$, $R_{\mathrm{harm}} = 0.351$): the model was less able to change the leaf's color, and the lesions therefore kept more of their color contrast against the healthy tissue.
\par
Adding image-space terms to the latent loss almost always brought the leaf's color closer to that of the canopy. These terms were added to three parent configurations trained with the latent loss alone: the reference configuration (star in Fig.~\ref{fig:harm-front}), the frozen-U-Net variant (diamond), and the frozen-U-Net variant without the intrinsic branch (triangle labeled none). Thin lines join each parent to the variants that added these terms to it, and 26 of the 28 lines point upward, to a higher $R_{\mathrm{harm}}$ (Table~\ref{tbl:S1}). The two that point downward are the variants with $\theta = 0$, whose image-space terms supervised only lightness, whereas $R_{\mathrm{harm}}$ measures the correction of chroma. Part of this gain was expected by construction, because $\mathcal{L}_{\mathrm{cast}}$ penalizes the same difference in mean chroma that $R_{\mathrm{harm}}$ measures. The two image-space objectives differed in lesion preservation: every line to a latent + RGB variant points to the left, to a lower $R_{\mathrm{pres}}$, whereas several latent + Lab variants improved both scores.
\par
The intrinsic input mainly affected lesion preservation. Four variants changed the intrinsic input of the frozen-U-Net variant (triangles in Fig.~\ref{fig:harm-front}). The three without the leaf's albedo (labeled none, shading, and masked) lowered $R_{\mathrm{pres}}$ sharply, from 0.862 to 0.567 or lower, and $R_{\mathrm{harm}}$ slightly, whereas the variant with the albedo alone kept $R_{\mathrm{pres}}$ nearly unchanged and raised $R_{\mathrm{harm}}$. This indicates that the color information in the leaf's albedo helped keep the lesion contrast. The shading added little to these scores, but both scores are computed on chroma, so they could not show whether the shading helped match the leaf's lighting to the canopy. In all 11 pairs of variants trained with and without the intrinsic branch under the same objective and loss weights, the variants with the branch (the diamond and the ten blue circles in Fig.~\ref{fig:harm-front}) scored higher on both $R_{\mathrm{pres}}$ and $R_{\mathrm{harm}}$ than their counterparts without it (the triangle labeled none and the ten open gray circles; Fig.~\ref{fig:harm-branch}). The latent + Lab objective did not make up for the missing branch: no variant without it reached the $R_{\mathrm{pres}}$ of the frozen-U-Net variant with the latent loss alone (0.727 at most, against 0.862).
\par
Four variants formed the Pareto front (Fig.~\ref{fig:harm-front}). Two of them scored higher than the reference configuration on both scores and were selected for synthesis: the one with the higher $R_{\mathrm{harm}}$ as H (U-Net fine-tuned; $R_{\mathrm{pres}} = 0.782$, $R_{\mathrm{harm}} = 0.656$), and the one with the higher $R_{\mathrm{pres}}$ as P (U-Net frozen; $R_{\mathrm{pres}} = 0.867$, $R_{\mathrm{harm}} = 0.548$).
\par
The same balance was visible on individual leaves (Fig.~\ref{fig:harm-examples}). On the first leaf, P and P without the intrinsic branch matched the leaf to the canopy about equally, but the lesions stayed reddish under P and turned duller and darker without the branch (Fig.~\ref{fig:harm-examples}a). On the second leaf, P left an orange-brown cast, whereas H brought the leaf close to the color of the canopy and kept its dark lesions (Fig.~\ref{fig:harm-examples}b). H could, however, wash out the lesions: on the third leaf, the reddish lesions were kept under P but faded into the dark green of the leaf under H (Fig.~\ref{fig:harm-examples}c). These examples are consistent with the scores of the two variants, with H higher on $R_{\mathrm{harm}}$ and P higher on $R_{\mathrm{pres}}$. Which of the two balances better supported disease recognition was tested by training classifiers on the synthetic tiles of each variant (Section~\ref{sec:res-paste-harm}).

\subsubsection{In-Place Translation Model}\label{sec:res-translation} 
\begin{figure}[pos=t]
        \centering
        \includegraphics[width=\columnwidth]{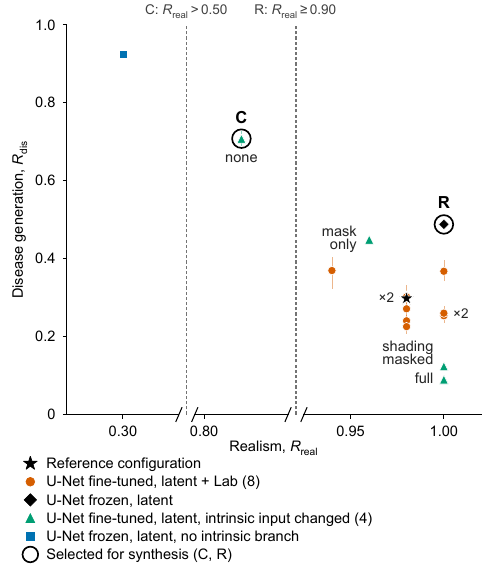}
        \caption{Selection of the in-place translation variants. Each point is one of the 15 variants, plotted by realism ($R_{\mathrm{real}}$) and disease generation ($R_{\mathrm{dis}}$). Vertical bars span the lowest to the highest seed of $R_{\mathrm{dis}}$, which is a three-seed mean; $R_{\mathrm{real}}$ was sorted for the seed-123 model only and has no bars. Dashed lines: the realism thresholds for C ($R_{\mathrm{real}} > 0.50$) and R ($R_{\mathrm{real}} \geq 0.90$). The realism axis has two breaks, and each threshold is drawn in the break that contains its value. Circled: C and R, each the variant with the highest $R_{\mathrm{dis}}$ among those that met its threshold. Text labels: the intrinsic input of the four variants that changed it. $\times 2$: two variants with nearly the same scores. Markers follow the groups of Table~\ref{tbl:trans-ablations}.}
        \label{fig:trans-front}
\end{figure}

The 15 variants of the in-place translation model were compared by their two scores (Fig.~\ref{fig:trans-front}; Table~\ref{tbl:S2}). The reference configuration scored 0.98 on $R_{\mathrm{real}}$ and 0.298 on $R_{\mathrm{dis}}$. The ablations changed three of its settings: the U-Net, the objective, and the intrinsic input (Table~\ref{tbl:trans-ablations}). Realism changed little across the ablations: 13 of the 15 variants had an $R_{\mathrm{real}}$ of 0.94 to 1.00, and only the two variants without the intrinsic branch fell below this range (0.82 and 0.30). The ablations therefore differed mainly in $R_{\mathrm{dis}}$. Freezing the U-Net raised $R_{\mathrm{dis}}$ both with the intrinsic branch, from 0.298 for the reference configuration (star in Fig.~\ref{fig:trans-front}) to 0.488 (diamond), and without it, from 0.708 (triangle labeled none) to 0.924 (square). This is the opposite of the harmonization model, in which fine-tuning the U-Net raised $R_{\mathrm{harm}}$ (Section~\ref{sec:res-harmonization}). The in-place translation model was trained on 1,271 windows, against 13,766 pairs for the harmonization model (Table~\ref{tbl:diffusion-settings}), so fine-tuning the whole U-Net on this small set may have led to overfitting and weakened the pretrained model's ability to draw new lesions on a healthy leaf.
\par
In the harmonization model, the image-space terms raised $R_{\mathrm{harm}}$ in 26 of the 28 variants that used them (Section~\ref{sec:res-harmonization}). In the in-place translation model, by contrast, adding Lab terms to the latent loss changed $R_{\mathrm{dis}}$ much less than changing the U-Net or the intrinsic input did: the eight latent + Lab variants (orange circles in Fig.~\ref{fig:trans-front}) scored 0.226 to 0.369, on both sides of the reference configuration (0.298). Within this range, $R_{\mathrm{dis}}$ generally rose with the weight $\rho$: the five variants with $\rho \leq 0.30$ scored below the reference configuration, and the three with $\rho = 1.00$ at or above it. Lowering $\theta$ from 1 to 0.5 changed $R_{\mathrm{dis}}$ by 0.015 or less, whereas raising $\kappa$ from 1 to 4 lowered it, slightly at $\rho = 0.30$ (from 0.271 to 0.254) and more at $\rho = 1.00$ (from 0.369 to 0.302).
\par
The intrinsic input had the largest effect. Across the five settings of the intrinsic input for the fine-tuned U-Net (the star and the four triangles in Fig.~\ref{fig:trans-front}), $R_{\mathrm{dis}}$ fell as the input carried more of the healthy leaf: from 0.708 with no intrinsic branch, through the mask-only (0.449), masked (reference configuration, 0.298), and shading-masked (0.124) inputs, to 0.090 with the full input. When the branch received the healthy leaf's albedo (the full and shading-masked inputs), the model largely reconstructed the healthy leaf even at the guidance scale of $w = 7$, which suggests that the albedo outweighed the class tag. The intrinsic branch thus acted as a constraint on the generated leaf: removing it raised $R_{\mathrm{dis}}$ for both U-Nets but lowered $R_{\mathrm{real}}$ (from the star to the triangle labeled none, and from the diamond to the square).
\par
The frozen-U-Net variant without the intrinsic branch (square in Fig.~\ref{fig:trans-front}) had the highest $R_{\mathrm{dis}}$ (0.924), but only 30\% of its leaves were judged realistic, far fewer than for any other variant (82 to 100\%), so it was not eligible for C. C was therefore the fine-tuned-U-Net variant without the intrinsic branch ($R_{\mathrm{dis}} = 0.708$, $R_{\mathrm{real}} = 0.82$). Among the variants with $R_{\mathrm{real}} \geq 0.90$, R was the frozen-U-Net variant ($R_{\mathrm{dis}} = 0.488$, $R_{\mathrm{real}} = 1.00$), slightly above the mask-only variant (0.449).
\par
\begin{figure*}[pos=t]
        \centering
        \includegraphics[width=\textwidth]{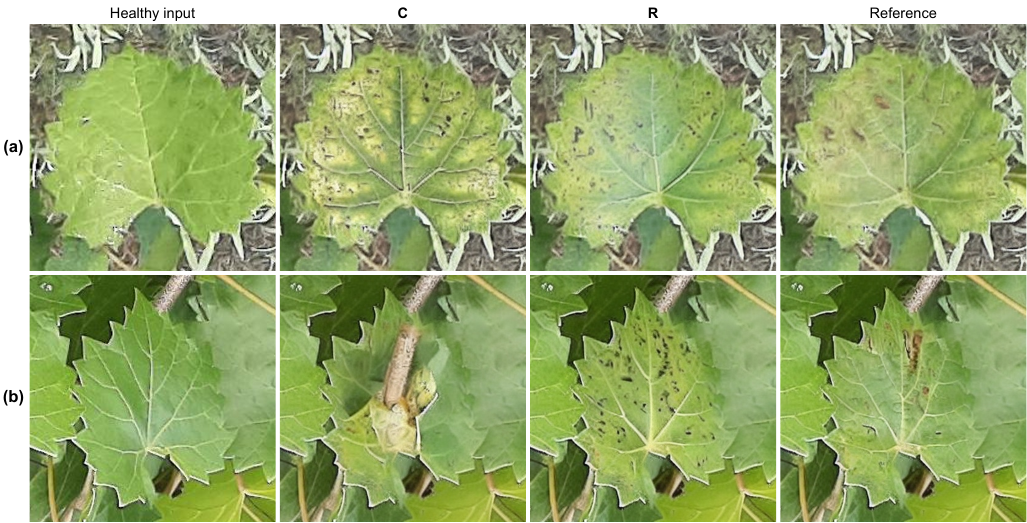}
        \caption{Examples of leaves converted by the in-place translation variants. In each row, a healthy leaf on a training tile, from an image not used to train the translation model, was converted with the same initial noise by the seed-123 model of C, R, and the reference configuration. Rows: (a) training camera A27P16, July 19, 2024; (b) training camera NP2, July 7, 2024. Columns: the healthy leaf before conversion, then the same window converted by C, by R, and by the reference configuration. Images are crops of the windows around the leaf. The rows were chosen to illustrate the differences between the variants, and individual leaves can differ from the mean scores in Table~\ref{tbl:S2}.}
        \label{fig:trans-examples}
\end{figure*}

Two healthy leaves were each converted by C, R, and the reference configuration (Fig.~\ref{fig:trans-examples}). On the first leaf, the three followed their order in $R_{\mathrm{dis}}$: C drew many dark spots across the leaf and yellowing between the veins, R drew dark spots with less yellowing, and the reference configuration drew only a few faint reddish spots and light yellowing (Fig.~\ref{fig:trans-examples}a). On the second leaf, C replaced the leaf with a stem-like shape, an example of the conversions that lowered its $R_{\mathrm{real}}$, whereas R and the reference configuration kept a realistic leaf and drew spots and lesions on it (Fig.~\ref{fig:trans-examples}b). Which of C and R better supported disease recognition was tested by training classifiers on the synthetic tiles of each (Section~\ref{sec:res-trans}).

\subsubsection{Training Length}
To test the effect of training length, six harmonization variants were also evaluated at 20,000 steps instead of 40,000, and all 15 translation variants were extended to 40,000 steps (Table~\ref{tbl:S3}). At 20,000 steps, $R_{\mathrm{harm}}$ was lower for all six harmonization variants, whereas $R_{\mathrm{pres}}$ was higher for three, lower for two, and the same for one. At 40,000 steps, $R_{\mathrm{dis}}$ was lower for 13 of the 15 translation variants, nearly unchanged for the variant with the full intrinsic input (from 0.090 to 0.087), and higher only for the frozen-U-Net variant without the intrinsic branch (from 0.924 to 0.943). The numbers of steps in Table~\ref{tbl:diffusion-settings} (40,000 for the harmonization model and 20,000 for the in-place translation model) were therefore kept.

\subsection{Classifiers Trained on Real Tiles}\label{sec:res-real}

\begin{figure}[pos=t]
        \centering
        \includegraphics[width=\columnwidth]{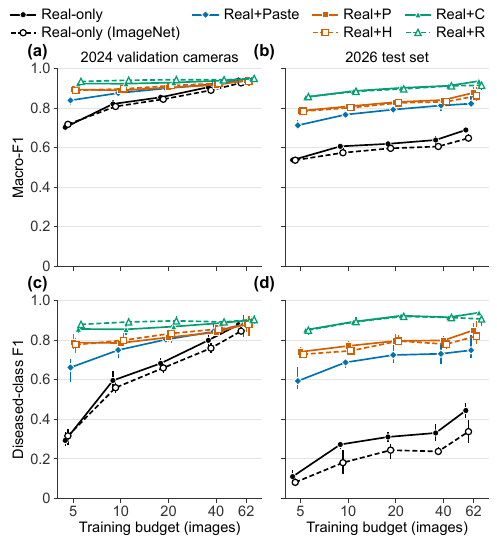}
        \caption{F1 scores of the seven classifier families at each training budget. Macro-F1 (a, b) and diseased-class F1 (c, d) on the three validation cameras of the 2024 season (a, c) and on the 2026 test set (b, d). Each point is the mean over the 15 runs of a family (three random orders and five seeds), or over its five runs at 62 images; bars span the lowest to the highest of the five seed means. The points of each budget are offset horizontally so that they do not overlap.}
        \label{fig:f1-budgets}
\end{figure}

\begin{table*}[width=\textwidth,cols=9,pos=t]
\caption{Macro-F1 and diseased-class F1 of the seven classifier families at the smallest and the full training budget (5 and 62 annotated images).}\label{tbl:f1-summary}
\footnotesize
\begin{tabular*}{\tblwidth}{@{} L@{\extracolsep{\fill}} *{8}{>{\centering\arraybackslash}p{38pt}} @{}}
\toprule
 & \multicolumn{4}{c}{2026 test set} & \multicolumn{4}{c}{2024 validation cameras} \\
\cmidrule(lr){2-5}\cmidrule(l){6-9}
 & \multicolumn{2}{c}{Macro-F1} & \multicolumn{2}{c}{Diseased-class F1} & \multicolumn{2}{c}{Macro-F1} & \multicolumn{2}{c}{Diseased-class F1} \\
\cmidrule(lr){2-3}\cmidrule(lr){4-5}\cmidrule(lr){6-7}\cmidrule(l){8-9}
Classifier & 5 & 62 & 5 & 62 & 5 & 62 & 5 & 62 \\
\midrule
Real-only & 0.537 & 0.689 & 0.110 & 0.444 & 0.703 & 0.942 & 0.293 & 0.878 \\
Real-only (ImageNet) & 0.537 & 0.648 & 0.081 & 0.338 & 0.718 & 0.927 & 0.316 & 0.846 \\
Real+Paste & 0.713 & 0.822 & 0.594 & 0.749 & 0.839 & 0.940 & 0.662 & 0.879 \\
Real+P & 0.786 & 0.878 & 0.741 & 0.851 & 0.894 & 0.940 & 0.788 & 0.882 \\
Real+H & 0.784 & 0.861 & 0.729 & 0.820 & 0.890 & 0.937 & 0.777 & 0.878 \\
Real+C & 0.855 & 0.937 & 0.852 & 0.939 & 0.923 & 0.948 & 0.856 & 0.902 \\
Real+R & 0.858 & 0.915 & 0.851 & 0.907 & 0.934 & 0.950 & 0.880 & 0.904 \\
\bottomrule
\end{tabular*}

\vspace{4pt}
\parbox{\tblwidth}{\footnotesize Column heads 5 and 62: number of annotated training images. Each value is the mean over the runs of a family (15 runs at 5 images, five at 62).}
\end{table*}

Real-only was first compared with Real-only (ImageNet) to test whether pretraining on the unlabeled vineyard tiles helped (Fig.~\ref{fig:f1-budgets}; Tables~\ref{tbl:f1-summary}, \ref{tbl:f1-test}, and \ref{tbl:f1-val}). On the 2026 test set, Real-only scored 0.023 to 0.041 higher in macro-F1 from 10 images on, reaching 0.689 against 0.648 at 62 images, and by a wider margin in diseased-class F1 at every budget, reaching 0.444 against 0.338. On the validation cameras, the two were closer: Real-only scored 0.010 to 0.016 higher in macro-F1 from 10 images on, reaching 0.942 against 0.927 at 62 images, and diseased-class F1 followed the same pattern. Pretraining on the unlabeled tiles therefore helped more on the 2026 test set than on the validation cameras, although the unlabeled tiles contained no image of 2026 and did include unannotated images of the validation cameras.
\par
With more annotated images, Real-only improved on both sets, but much more on the validation cameras. From 5 to 62 images, its macro-F1 rose from 0.703 to 0.942 on the validation cameras but only from 0.537 to 0.689 on the 2026 test set, and its diseased-class F1 from 0.293 to 0.878 but only from 0.110 to 0.444 (Table~\ref{tbl:f1-summary}). The difference between the two sets thus widened with the budget, from about 0.17 to 0.25 in macro-F1. The improvement is consistent with the growing number of diseased training tiles, from an average of 4.7 at 5 images to 56 at 62 images (Table~\ref{tbl:budget-tiles}). On the 2026 test set, however, Real-only rarely predicted the diseased class: on average, it predicted diseased for 14 of the 500 tiles at 5 images and for 61 at 62 images, whereas 214 were diseased. Even at 62 images, at least 70\% of the diseased tiles were missed, and most of them were labeled healthy (healthy-class F1 of 0.663, against 0.960 for the background class; Table~\ref{tbl:f1-test}).
\par
A possible reason for the smaller improvement on the 2026 test set is the change in the images between the two seasons, the cross-season shift. Every added image came from the 2024 season, so the larger budgets gave the classifier more tiles taken in the same season and at the same camera height as the validation tiles, but none taken under the conditions of 2026. A likely source of this shift is the lower camera height in 2026 (0.3~m above the cordon instead of 1~m), which made the leaves and their symptoms appear larger and may also have changed the lighting and shading in the images. Seasonal variation and the five vines not monitored in 2024 may have added to it. Diseased tiles also remained about 5 to 6\% of the real tiles at every budget (Table~\ref{tbl:budget-tiles}), so the classifier learned the diseased class from few examples, all taken under the conditions of 2024, which may explain why it labeled most diseased tiles of 2026 as healthy. Part of the difference may also come from the larger share of diseased tiles in the test set (Section~\ref{sec:limitations}).

\subsection{Classifiers Trained on Real and Synthetic Tiles}\label{sec:res-synthetic}

The five classifier families trained with pasted or synthetic tiles (Real+Paste, Real+P, Real+H, Real+C, and Real+R) were compared with Real-only at each training budget (Fig.~\ref{fig:f1-budgets}; Table~\ref{tbl:f1-summary}). The comparison tested whether adding these tiles to the real tiles improved disease recognition and reduced the difference between the validation cameras and the 2026 test set found in Section~\ref{sec:res-real}.

\subsubsection{Copy-Paste and Harmonization}\label{sec:res-paste-harm}
On the 2026 test set (Table~\ref{tbl:f1-test}), Real+Paste, Real+P, and Real+H scored higher than Real-only in both macro-F1 and diseased-class F1 at every budget. At 5 images, Real+Paste reached a macro-F1 of 0.713 against 0.537 for Real-only, and at 62 images 0.822 against 0.689. On the validation cameras (Table~\ref{tbl:f1-val}), the three families also scored higher than Real-only in both metrics at 5 to 40 images, but not at 62 images, where their macro-F1 was slightly lower (0.937 to 0.940 against 0.942) and their diseased-class F1 was close to that of Real-only (0.878 to 0.882 against 0.878). On both sets, the gain over Real-only in diseased-class F1 was largest at the smallest budget, where real diseased tiles were scarcest (4.7 on average at 5 images, against 56 at 62; Table~\ref{tbl:budget-tiles}).
\par
The pasted and synthetic tiles of these families were generated from 2024 training tiles and PlantVillage leaves, so the classifier still saw no tile from the 0.3~m camera height or from the 2026 season. They nevertheless reduced the difference between the two sets: at 62 images, macro-F1 on the 2026 test set was 0.06 to 0.12 below that on the validation cameras, against 0.25 for Real-only (Table~\ref{tbl:f1-summary}). On the 2024 validation cameras, 56 real diseased tiles were already sufficient for Real-only to reach a diseased-class F1 of 0.878 under the same season and camera height as in training, which may explain why the added tiles brought little further gain there at 62 images. On the 2026 test set, by contrast, the 56 real diseased tiles were not enough (Section~\ref{sec:res-real}). With 488 pasted or synthetic diseased tiles added at the full budget, filling a quarter of every training batch, these three families predicted diseased for 147 to 187 of the 500 tiles on average, against 61 for Real-only, whereas 214 were diseased. Their healthy-class F1 rose as well (0.757 to 0.814 at 62 images, against 0.663 for Real-only; Table~\ref{tbl:f1-test}), so most of the additional diseased predictions were correct. The added tiles may thus have compensated for the small number of real diseased tiles and kept the classifier from labeling diseased tiles as healthy under the cross-season shift. This comparison does not separate the larger share of diseased tiles in each batch from the new diseased leaves that the added tiles carried, because no classifier was trained with the real diseased tiles alone at this share.
\par
Real+P and Real+H, which differed from Real+Paste only in the harmonization, scored higher than it in both metrics on the 2026 test set at every budget, with a macro-F1 of 0.786 and 0.784 against 0.713 at 5 images. The ranges of their five seed means lay above that of Real+Paste in both metrics up to 10 images, and up to 20 for Real+P, but overlapped it at 40 and 62 images (Table~\ref{tbl:f1-test}). On the validation cameras, they scored higher than Real+Paste in both metrics at 5 to 20 images and within 0.004 of it in macro-F1 at 40 and 62 images. On both sets, the gain from harmonization was largest at 5 images, suggesting that matching the pasted leaf's color and lighting to the canopy reduced pasting artifacts that could otherwise mislead the classifier when real diseased tiles were scarcest.
\par
Between the two harmonization families, Real+P scored slightly higher than Real+H on the 2026 test set, in macro-F1 at every budget and in diseased-class F1 at every budget except 20 images, where the two tied. On the validation cameras, the higher of the two changed with the budget in both metrics: Real+P at 5 and 62 images, and Real+H at 10 to 40 images. The choice between P, which preserved the lesions better, and H, which harmonized the pasted leaf better (Section~\ref{sec:res-harmonization}), therefore made little difference to the classifier: at every budget on both sets, the ranges of the five seed means of Real+P and Real+H overlapped (Tables~\ref{tbl:f1-test} and \ref{tbl:f1-val}).

\subsubsection{In-Place Translation}\label{sec:res-trans}
On the 2026 test set (Table~\ref{tbl:f1-test}), Real+C and Real+R scored higher than Real-only in both metrics at every budget. At 5 images, they reached a macro-F1 of 0.855 and 0.858 against 0.537 for Real-only, and a diseased-class F1 of 0.852 and 0.851 against 0.110; at 62 images, they reached 0.937 and 0.915 against 0.689, and 0.939 and 0.907 against 0.444. On the validation cameras (Table~\ref{tbl:f1-val}), both families also scored higher than Real-only in both metrics at every budget, including 62 images (macro-F1 0.948 and 0.950 against 0.942), where Real+Paste, Real+P, and Real+H did not, although at 62 images the ranges of the five seed means overlapped that of Real-only. The validation cameras were also not independent of the translation model, whose labeled leaf masks came from all eight 2024 cameras (Section~\ref{sec:leaf-annotation}). The 2026 test set, which no model had seen, is therefore the out-of-domain comparison for these two families. On that set, their macro-F1 at 62 images was within 0.04 of that on the validation cameras, against a difference of 0.25 for Real-only (Table~\ref{tbl:f1-summary}).
\par
Real+C and Real+R also scored higher than Real+P and Real+H in both metrics at every budget on both sets. On the 2026 test set, each translation family scored 0.038 to 0.084 higher than each harmonization family in macro-F1 and 0.056 to 0.147 higher in diseased-class F1; at 5 to 40 images, the ranges of the five seed means did not overlap in either metric (Table~\ref{tbl:f1-test}). On the validation cameras, the margins were smaller at every budget (Table~\ref{tbl:f1-val}). One possible reason is the domain of the leaves from which the classifiers learned the diseased class. The synthetic tiles, a quarter of every batch and all labeled diseased, far outnumbered the real diseased tiles, which made up about 5 to 6\% of the real tiles (Section~\ref{sec:classifier}; Table~\ref{tbl:budget-tiles}). Their number and their share of each batch were the same in all five families, so the differences among the families reflect what the tiles showed and not how many were added. For Real+P and Real+H, the diseased leaves of these tiles came from PlantVillage, where each leaf was photographed individually on a plain background (Section~\ref{sec:plantvillage}), and the harmonization model brought their color closer to the canopy but was designed to keep their lesions (Section~\ref{sec:harmonization}). These classifiers thus learned the diseased class largely from leaves of a different domain from that of the test tiles. For Real+C and Real+R, the symptoms were drawn on the healthy vineyard leaves themselves by the translation model, which had been trained on diseased and healthy vineyard leaves of 2024 (Section~\ref{sec:translation}). These classifiers thus learned the diseased class from leaves closer to those on which they were tested.
\par
The two translation families scored within 0.005 of each other in both metrics on the 2026 test set at 5 to 40 images, and Real+C scored 0.021 higher in macro-F1 and 0.032 higher in diseased-class F1 at 62 images, where the ranges of the five seed means did not overlap. On the validation cameras, Real+R scored higher at every budget, by up to 0.017 in macro-F1 and 0.037 in diseased-class F1, and their ranges did not overlap at 5 and 10 images. Neither of the two balances between disease generation and realism (Section~\ref{sec:res-translation}) was thus ahead on both sets. One possible reason for the advantage of Real+R on the validation cameras is that R produced more realistic leaves with milder symptoms than C ($R_{\mathrm{real}} = 1.00$ against $0.82$; $R_{\mathrm{dis}} = 0.488$ against $0.708$), which may more closely resemble the smaller, less prominent symptoms visible in the 2024 images.

\subsubsection{Annotation Effort}\label{sec:res-effort}

The scores at 5 annotated images also show how far the annotation effort could be reduced (Fig.~\ref{fig:f1-budgets}; Table~\ref{tbl:f1-summary}). On the 2026 test set, all five families trained with pasted or synthetic tiles reached a macro-F1 of 0.713 to 0.858 and a diseased-class F1 of 0.594 to 0.852 at 5 annotated images, one per training camera, above the 0.689 and 0.444 of Real-only trained on all 62 images. On the validation cameras, none of them at 5 images reached Real-only at 62 images in macro-F1 (0.839 to 0.934 against 0.942), and only Real+R did so in diseased-class F1 (0.880 against 0.878). Five annotated images with pasted or synthetic tiles were therefore enough to outperform 62 annotated images used alone on the 2026 test set, though not in macro-F1 on the 2024 validation cameras.
\par
This reduction applies to the tile labels of the classifier once a diffusion model is available: about 98 labeled tiles at 5 images, against 1,157 at 62 (Table~\ref{tbl:budget-tiles}). The pasted and synthetic tiles also required the healthy-leaf masks of the annotated images, and the diffusion models themselves required leaf masks prepared in advance (Section~\ref{sec:leaf-annotation}). The harmonization model used only the 1,396 unlabeled leaf masks and public PlantVillage leaves, whereas the in-place translation model required the 1,504 labeled leaf masks.

\subsection{Deployment on the Camera}\label{sec:res-deploy}

The classifiers discussed in this section are single runs of Real+C and Real-only, each trained on all 62 annotated images with seed 123. Real+C was chosen because it achieved the highest macro-F1 and diseased-class F1 at 62 images on the 2026 test set (Table~\ref{tbl:f1-test}), and Real-only was included for comparison. Because Real+C has not yet operated in the vineyard for a season, both classifiers were applied to the 2026 images after the season, and the processing time of Real+C was measured on the camera.

\subsubsection{Whole-Canopy Recognition}
\begin{figure*}[pos=t]
        \centering
        \includegraphics[width=\textwidth]{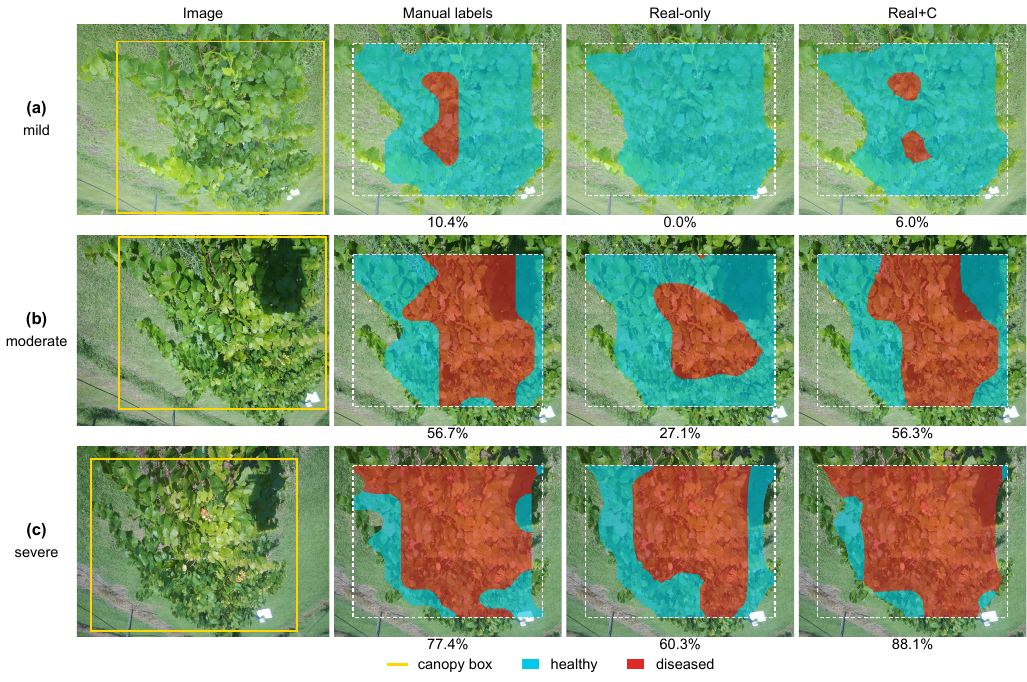}
        \caption{Whole-canopy disease maps of three 2026 images of camera A27P15, with (a) mild (July 1), (b) moderate (July 25), and (c) severe (August 16) disease damage by visual inspection. Columns: the image with its canopy box, the map merged from the manual tile labels, and the maps of Real-only and Real+C, each from one run (62 images, seed 123). The maps show the region inside the canopy box. Cyan: healthy; red: diseased. The dashed box encloses the scored area; untinted regions inside it are background. The percentage below each map is the disease coverage, the diseased share of the canopy area.}
        \label{fig:canopy-maps}
\end{figure*}

For whole-canopy recognition, each image was tiled differently from the way described in Section~\ref{sec:tile-annotation} to obtain a finer-grained map. Each image was first cropped to its canopy box, which was split into $640 \times 640$~px tiles with 50\% overlap, and the classifier gave each tile a probability for each class. To merge these probabilities into a map of the canopy, the probabilities of each tile were assigned to all of its pixels and weighted by a Gaussian window centered on the tile, as is common when overlapping windows are merged \citep{isensee2018nnu}, with a standard deviation of 160~px, so that the weight was 1 at the center, about 0.14 at the middle of each edge, and 0.02 at the corners. For each pixel, the weighted probabilities of the tiles covering it were summed and divided by the sum of their weights. Only the pixels covered by four tiles were kept, so the outer 320~px of each canopy box were excluded (outside the dashed box in Fig.~\ref{fig:canopy-maps}). Finally, a pixel was taken as canopy if its background-class probability was below 0.5, mirroring the 50\% rule used to label background tiles (Section~\ref{sec:tile-annotation}), and a canopy pixel as diseased if its diseased-class probability was equal to or greater than its healthy-class probability. The disease coverage of an image was the share of its canopy pixels that were diseased.
\par
Three 2026 images of camera A27P15 not in the test set were mapped with Real+C and Real-only, one at each of three visually assessed disease levels (mild, moderate, and severe). The 99 overlapping tiles of each image, 297 in all, were labeled with the rules in Section~\ref{sec:tile-annotation}, and the labels were merged into a ground-truth label map in the same way, with each label taken as a probability of 1 for its class. The maps of Real+C and Real-only were compared with the label map at each disease level (Fig.~\ref{fig:canopy-maps}).
\par
In these maps, Real-only marked no disease in the mild canopy and less disease than the label map in the other two, whereas the disease coverage of Real+C was closer to that of the label map in the mild and moderate canopies (6.0\% against 10.4\% and 56.3\% against 56.7\%) and higher in the severe one (88.1\% against 77.4\%). Over all three images, the disease coverage of Real+C differed from that of the label map by 5 percentage points on average, against 19 for Real-only.
\begin{figure}[pos=t]
        \centering
        \includegraphics[width=\columnwidth]{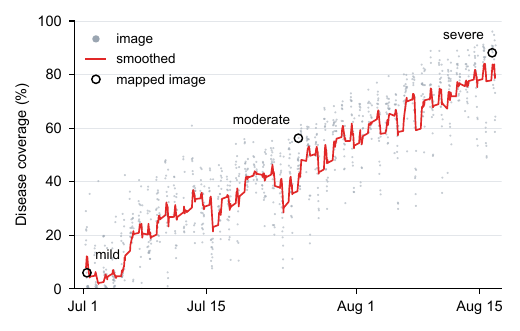}
        \caption{Disease coverage of vine A27P15 over the 2026 disease season, computed after the season with Real+C (62 images, seed 123). Gray dots: images kept after the quality check; red line: smoothed coverage. Open circles: the three images of Fig.~\ref{fig:canopy-maps}.}
        \label{fig:season-coverage}
\end{figure}
\par
To track the disease over the season, Real+C was applied after the season to every canopy-cropped image taken by each camera in 2026, and the disease coverage of each vine was plotted against time. Images degraded by lens condensation or solar glare yielded disease coverages that deviated substantially from those of temporally adjacent images and were therefore excluded. Specifically, an image was removed if it was captured before 08:00, when glare from the low sun was common, or if the Laplacian variance of its grayscale image, a measure of sharpness~\citep{pech2000diatom}, fell below 42\% of that camera's median, a threshold set via visual inspection of 99 images. This removed 1,169 of the 11,766 images processed (9.9\%; 7.9 to 11.3\% per camera). The disease coverage of the remaining images was smoothed with the adaptive exponentially weighted moving average of \citet{chiang2025budcam}, which clips the deviation of each image so that a single outlying image moves the curve only slightly. As an example, the disease coverage of vine A27P15 remained relatively low in the first days of July, then rose throughout the season and reached about 80 to 85\% in mid-August (Fig.~\ref{fig:season-coverage}). The other ten vines followed a similar course: their daily median disease coverage was 3 to 50\% in the first three days of July and 39 to 96\% in mid-August, the lowest end value being that of NP2, whose lens was at times covered by leaves in August (Fig.~\ref{fig:limitations}).

\subsubsection{Processing Time}
To shorten the processing time on the camera, Real+C was exported to NCNN~\citep{Ni_ncnn_2017} in half precision (FP16). The processing time was measured on the Raspberry Pi~5 from reading a canopy-cropped image to saving its disease map. It excludes the detection of the canopy by the YOLO11m detector (Section~\ref{sec:tile-annotation}), which took about 3~s on the camera. On the largest canopy crop ($4,480 \times 3,200$~px; 117 overlapping tiles), the exported model took 195.7~s, about 30\% less than the 278.3~s of the original PyTorch model in single precision (FP32). The export did not affect recognition: on the camera, the exported and original models assigned all 500 tiles of the 2026 test set to the same classes, with a macro-F1 of 0.931 and a diseased-class F1 of 0.930. These are the scores of a single run and thus differ from the five-run means in Table~\ref{tbl:f1-test}.
\par
The rest of the operating cycle (waking from sleep, capturing the image, detecting the canopy with YOLO11m, transmitting the disease coverage, and returning to sleep) added about 2~min, so a full cycle took about 5~min. By comparison, the MAE-pretrained ViT-Base classifier that the cameras ran in the vineyard during the 2026 season (Section~\ref{sec:classifier}) needed about 9~min to process an image and 11~min for a full cycle, and the bud counting of \citet{chiang2025budcam} took about 3~min. With Real+C, the camera can therefore sleep for about 25~min of each 30-min interval, against 19~min with the ViT-Base classifier.

\subsection{Comparison with Previous Studies}\label{sec:res-comparison}
The scores of earlier studies cannot be compared directly with those above, because the crops, classes, images, and metrics differ. The studies are therefore compared with this study by the labels they used, the images they were tested on, and the baselines of their synthetic images (Table~\ref{tbl:comparison}), and by where their models ran.

\begin{table*}[width=\textwidth,cols=6,pos=t]
\caption{Training data, test images, and baselines of earlier canopy disease recognition and generative augmentation studies and of this study. The scores were obtained on different crops, classes, images, and metrics and cannot be compared directly. IoU: intersection over union; mIoU: mean IoU; mAP: mean average precision, at an IoU threshold of 0.50 (mAP@50) or averaged over thresholds of 0.50 to 0.95 (mAP@50:95); FID: Fr\'echet inception distance; FD: Flavescence dor\'ee; GAN: generative adversarial network; IoT: Internet of Things; UAV: unmanned aerial vehicle.}\label{tbl:comparison}
\footnotesize
\begin{tabular*}{\tblwidth}{@{} >{\raggedright\arraybackslash}p{58pt} @{\extracolsep{\fill}} >{\raggedright\arraybackslash}p{72pt} >{\raggedright\arraybackslash}p{104pt} >{\raggedright\arraybackslash}p{76pt} >{\raggedright\arraybackslash}p{66pt} >{\raggedright\arraybackslash}p{96pt} @{}}
\toprule
Study & Crop and task & Training images and labels & Test images & Baselines & Reported result \\
\midrule
\multicolumn{6}{@{}l}{\textit{Canopy disease recognition}} \\
\addlinespace[3pt]
\citet{hernandez2024downymildew} & Grapevine, downy mildew; sub-image classification & 224 canopy images, 34,124 overlapping $800 \times 800$~px sub-images (43\% symptomatic) & 45 held-out images (6,820 sub-images) of the same 14 plots & -- & F1 0.92, IoU 0.83; on Graciano about 0.76 and 0.52 \\
\citet{liu2022near} & Grapevine, downy mildew; segmentation & 2,383 strobe-lit images, $1,352 \times 1,125$~px tiles, pixel masks on 687 tiles & 463 of the 687 tiles, from the same fungicide trial & -- & mIoU 83.07\%; 0.151~s per image on a Jetson AGX Xavier \\
\citet{kontogiannis2024cloud} & Grapevine, downy mildew; object detection & About 9,800 bounding boxes on 1,200 images from IoT cameras and UAVs, one cultivar & 300 further images of the same vineyard and season & -- & mAP@50 up to 0.995 (Faster R-CNN) and 0.99 (MobileNetV3) \\
\citet{boulent2020flavescence} & Grapevine, Flavescence dor\'ee; patch classification & 7,386 regions of interest from 894 images, $224 \times 224$~px & Chardonnay; Ugni-Blanc, without FD training examples & -- & True positive rate 98.48\% (Chardonnay) and 8.3\% (Ugni-Blanc) \\
\addlinespace
\multicolumn{6}{@{}l}{\textit{Generative augmentation}} \\
\addlinespace[3pt]
\citet{muhammad2023diffusionplants} & Grape and tomato leaves; diffusion inpainting (RePaint) & 1,800 grape and 5,800 tomato PlantVillage leaf images & No classifier tested & InstaGAN & FID 69.05 against 114.28 (grape) \\
\citet{cap2022leafgan} & Cucumber leaves; GAN translation (LeafGAN) & 12,000 field images & 4,389 images from other farms & Real only; CycleGAN & ResNet-101 accuracy +7.4 points (71.3\% to 78.7\%); CycleGAN +0.7 \\
\citet{chen2024synthetic} & Weeds; classifier-guided diffusion (ADM-G), whole images & CottonWeedID10 (4,685 images) and DeepWeeds (17,509 images) & A random 10\% of each dataset & Real only & Top-1 accuracy of four classifiers up to +1.17 and +0.62 points \\
\citet{modak2024enhancing} & Weed plots; Stable Diffusion 1.5, whole scenes & 2,074 tractor-camera images; boxes from a YOLOv8x teacher & 15\% of the same image set & Traditional augmentations, including copy-paste & mAP@50:95 of three YOLO detectors +0.026 to +0.068 \\
\addlinespace
This study & Muscadine, black rot and angular leaf spot; tile classification & 5 to 62 annotated images of the 2024 season, one class per $640 \times 640$~px tile; harmonized and translated synthetic tiles; leaf masks for the diffusion models & 500 tiles of the 2026 season at a lower camera height, from 11 vines, five of them not monitored in 2024 & Real-only; copy-paste (Real+Paste) & Macro-F1 at 5 images 0.855 (Real+C), against 0.537 (Real-only) and 0.713 (Real+Paste) \\
\bottomrule
\end{tabular*}
\end{table*}

\par
Among canopy disease recognition studies, \citet{hernandez2024downymildew} posed detection as a classification task, as in this study, and labeled the $800 \times 800$~px sub-images of 224 canopy images. \citet{liu2022near} and \citet{kontogiannis2024cloud} relied on finer-grained annotations, pixel masks of the lesions and bounding boxes of the leaves, respectively, and \citet{boulent2020flavescence} on 7,386 regions of interest (Table~\ref{tbl:comparison}). This study used tile-level labels comparable to the sub-image labels of Hern\'andez et al. and coarser than the pixel masks, bounding boxes, and smaller patches of the other studies, on far fewer annotated images (5 to 62), although the diffusion models also required leaf masks (Section~\ref{sec:leaf-annotation}). The test images also differed. Hern\'andez et al., Liu et al., and Kontogiannis et al. tested on images from the same plots, trial, or vineyard as their training images. Where a cultivar had few or no training examples, the scores dropped: the F1 score of Hern\'andez et al. was about 0.76 on Graciano, the cultivar with the fewest training images, against 0.92 overall, and the true positive rate of Boulent et al. fell from 98.48\% on Chardonnay to 8.3\% on Ugni-Blanc, a cultivar without Flavescence dor\'ee training examples. The classifiers of this study were tested on a later season, which provided no training images. Real-only dropped in a similar way, its macro-F1 at 62 images falling from 0.942 on the 2024 validation cameras to 0.689 on the 2026 test set, whereas Real+C reached 0.948 and 0.937 (Table~\ref{tbl:f1-summary}).
\par
Among generative augmentation studies, the synthetic images were tested against different baselines and on different test images (Table~\ref{tbl:comparison}). \citet{muhammad2023diffusionplants} evaluated diffusion-based inpainting of PlantVillage leaves only by image-quality metrics, without training a classifier. LeafGAN~\citep{cap2022leafgan}, the closest to the in-place translation of this study, converted healthy field leaves into diseased ones and improved a classifier on images from other farms, but it assumed one centered leaf per image and was not compared with copy-paste. \citet{chen2024synthetic} compared their synthetic weed images only with real-only training, and \citet{modak2024enhancing} compared theirs with copy-paste and other traditional augmentations; both tested on a held-out part of the same image set. None of these studies therefore combined a copy-paste baseline with test images from another farm or season. In this study, the synthetic tiles were compared with both Real-only and copy-paste (Real+Paste) at five training budgets and tested on a later season: at 5 annotated images, Real+C reached a macro-F1 of 0.855 on the 2026 test set, against 0.537 for Real-only and 0.713 for Real+Paste (Table~\ref{tbl:f1-summary}).
\par
The earlier studies also differed in where their models ran. \citet{hernandez2024downymildew} collected part of their images from a moving ground vehicle and suggested deploying the model on such vehicles in future work. \citet{liu2022near} ran their segmentation network, intended for a field robot, on a Jetson AGX Xavier at 0.151~s per image, whereas \citet{kontogiannis2024cloud} uploaded the images of fixed cameras and UAVs to a cloud service that hosted their larger detectors. \citet{morellos2024iot} ran a leaf classifier at 0.33~s per image on a Raspberry Pi~4 carried by hand or mounted on an unmanned ground vehicle. The systems carried by a vehicle or by hand, however, observe a vine only as they pass, and the cloud service needs every image to be uploaded. In contrast, the classifier in this study was run on the Raspberry Pi~5 of the fixed camera itself: it mapped the largest canopy crop in 195.7~s, excluding canopy detection, and a full operating cycle took about 5~min (Section~\ref{sec:res-deploy}). Although these times are not directly comparable to those reported above, which were measured on different images and hardware, they are well within the 30-min interval between consecutive captures. Each camera can therefore map every image it takes and track its vine's disease coverage throughout the season, as in the record computed after the 2026 season (Fig.~\ref{fig:season-coverage}).

\subsection{Limitations}\label{sec:limitations}
\begin{figure*}[pos=t]
        \centering
        \includegraphics[width=\textwidth]{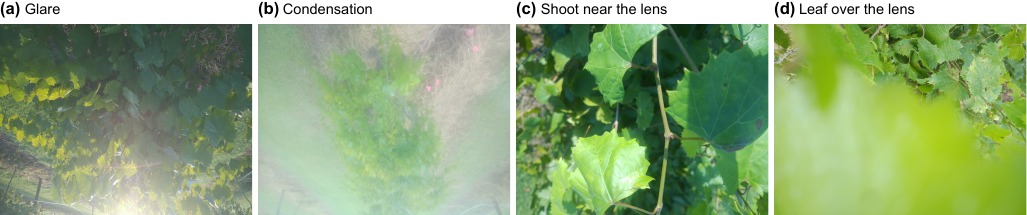}
        \caption{Examples of degraded images from the 2026 season. (a) Glare from the low sun (NP12, August 15, 07:34). (b) Condensation on the lens in the afternoon (NP10, August 6, 15:00). (c) Focus on a shoot near the lens, which left the canopy behind it blurred (NP2, August 16, 08:33). (d) A leaf covering the lens (NP2, August 3, 14:00).}
        \label{fig:limitations}
\end{figure*}

Because each camera was fixed in one position and photographed its vine at set times, the viewpoint and the lighting of its images could not be controlled. When the sun was low around sunrise and sunset, glare washed out the canopy (Fig.~\ref{fig:limitations}a). Lens condensation also blurred the images, most commonly in the morning but sometimes later in the day (Fig.~\ref{fig:limitations}b). Such images gave disease coverages that differed widely from those of the adjacent images. Images taken before 08:00 and blurred images were therefore removed before constructing the season curves (Section~\ref{sec:res-deploy}), although this check did not remove every image with glare near sunset. Lighting also affected the retained images: on A27P15, for example, images taken from 08:00 to 10:00 showed a disease coverage about 10 percentage points higher than those taken from 13:00 to 16:00 on the same day, whereas on other cameras the difference was often reversed. Although the smoothed curve followed the course of the season, its changes within a day therefore partly reflected the lighting rather than the disease.
\par
The height of the camera above the vine involved a trade-off. In 2024, at 1~m above the cordon, small spots and lesions covered few pixels and were difficult to recognize, even for the annotators, because they resembled dark patches of shadow and gaps left by fallen leaves. The cameras were therefore lowered to 0.3~m in 2026, which made the symptoms appear larger but caused two problems. First, as the canopy grew, shoots and leaves reached the lens and either became the point of focus, so that the canopy behind them was blurred (Fig.~\ref{fig:limitations}c), or covered part of the lens (Fig.~\ref{fig:limitations}d). Second, the field of view contained fewer leaves, so the disease coverage of a vine could depend on a few leaves, or on a single leaf in front of the lens, rather than on the whole canopy. Such images were not always removed by the quality check: on August 9, an image of NP2 with a leaf covering part of the lens passed it with a disease coverage of 21.4\% from Real+C, against 78.3\% and 80.0\% for the images taken half an hour before and after. Neither height therefore allowed the current camera to record the symptoms in enough detail and to view the whole canopy at the same time.
\par
The 2026 test set also has limits. Because the season, the camera height, and the share of diseased tiles differed between the 2024 images and this set, and five of its vines had not been monitored in 2024, the drop in scores on it (Section~\ref{sec:res-real}) cannot be attributed to camera height alone. Diseased tiles were deliberately over-represented in this set (Section~\ref{sec:tile-annotation}), so its scores apply to that share: where fewer tiles are diseased, as early in the season, the same error rates give a lower precision for the diseased class. The set is also small (500 tiles from 60 images), and Real+C was chosen over Real+R for the camera by a difference of 0.021 in macro-F1 on it (Table~\ref{tbl:f1-summary}).
\par
Three limitations concern the labels and the disease coverage. First, angular leaf spot and black rot were combined into a single diseased class, so the classifier detects foliar disease but does not distinguish between the two diseases. Second, the tiles were labeled from the images by trained annotators (Section~\ref{sec:tile-annotation}), and the labels were not reviewed by a plant pathologist. Tiles that could not be labeled with confidence were excluded from training, validation, and testing, so the scores describe tiles with clear symptoms or none, whereas on the camera the classifier also has to classify the uncertain tiles. Third, because a tile was labeled diseased whenever at least one leaf in it showed clear symptoms (Section~\ref{sec:tile-annotation}), disease coverage measures the share of the canopy near symptomatic leaves rather than the area of the lesions, so a few lesions spread over many tiles give a high coverage. It should therefore not be read as disease severity. The maps were also checked against label maps built in the same way from three images of one vine (Fig.~\ref{fig:canopy-maps}), rather than against outlined lesions, and the season curves were not compared with disease ratings made in the vineyard.

\section{Conclusion}
This study presented VineFuse, a label-efficient pipeline for recognizing foliar disease in whole-canopy images of muscadine grapevines from fixed cameras. Its classifier assigns each canopy tile to the background, diseased, or healthy class and runs on the Raspberry Pi~5 in the camera. The classifier's encoder was pretrained on unlabeled vineyard tiles, additional diseased training tiles were generated by two diffusion models from the annotated images themselves, and classifiers trained on 5 to 62 annotated images of 2024 were evaluated on images from the held-out cameras of 2024 and from the 2026 season.
\par
Pretraining the encoder on the unlabeled vineyard tiles improved the classifier at 10 or more annotated images, most clearly on the 2026 season, where its macro-F1 at 62 images was 0.689, against 0.648 with the encoder pretrained on ImageNet-1K only. For synthesis, two variants of each diffusion model were selected to balance competing goals: lesion preservation against harmonization, and disease generation against realism. More annotated images raised the macro-F1 of classifiers trained on real tiles alone from 0.703 to 0.942 on the held-out cameras of 2024, but only from 0.537 to 0.689 on the 2026 season, which was recorded with lower cameras and included five vines not monitored in 2024. With pasted or synthetic tiles, classifiers trained on 5 annotated images reached a macro-F1 of 0.713 to 0.858 on the 2026 season, above the 0.689 of those trained on all 62 images with real tiles alone. On the held-out cameras of 2024, however, they remained below those classifiers. Classifiers trained with translated tiles scored higher than those trained with harmonized tiles in macro-F1 and diseased-class F1 at every budget on both sets.
\par
Of the two classifiers trained with translated tiles, the one with the higher macro-F1 at 62 images on the 2026 season was chosen for the camera. In its predicted disease maps of three images, the diseased share of the canopy differed from that of the label maps by 5 percentage points on average, against 19 for the classifier trained on real tiles alone, and over the season, this share rose for one vine from low values in early July to about 80 to 85\% in mid-August. Exported to NCNN in half precision, it processed an image on the Raspberry Pi~5 in at most 195.7~s, and the camera's full cycle, from waking to returning to sleep, took about 5~min, leaving it asleep for about 25~min of each 30-min interval.
\par
These results are limited in three ways: the classifiers were tested at a single vineyard with two muscadine cultivars and one advanced selection, their diseased class does not distinguish black rot from angular leaf spot, and neither camera height allowed the symptoms to be recorded in enough detail and the whole canopy to be viewed at the same time. In future seasons, the 16-megapixel camera modules will therefore be replaced with 64-megapixel ones, which will be mounted about 1~m above the cordon, so that the symptoms are recorded in more detail than in 2024 while the whole canopy stays in view and the lens stays clear of the leaves that covered it in 2026. In addition, because the fixed cameras see only the top of the canopy, a quadruped robot will walk the vineyard rows autonomously and photograph the sides of the canopy, where shade and temperature may favor disease. The same training procedure could then be used to train classifiers for both views from few annotated images. Together, the two views would provide more thorough monitoring of foliar disease in muscadine vineyards than the fixed cameras alone.

\section*{Acknowledgments}
The authors gratefully acknowledge the support of U.S. National Science Foundation Experiential Learning for Emerging and Novel Technologies (ExLENT) Program (Award No. 2322535), USDA-CBG (Award No. 2024-38821-42099), USDA-NIFA (Award No. 2023-69017-40560), the Richard P. Kimmel and Laurine Kimmel Charitable Foundation, Nebraska Research Initiative (2026), and NSF-EPSCoR (Award No. 2420405).

\section*{Declaration of generative AI and AI-assisted technologies in the writing process}
During the preparation of this manuscript, the authors used Anthropic Claude to edit the text and improve the readability of the manuscript. After using these tools, the authors reviewed and edited the content as needed and take full responsibility for the content of the published article.
\printcredits

\bibliographystyle{cas-model2-names}

\bibliography{cas-refs}

\clearpage
\onecolumn
\appendix

\section{Training Objectives and Variants of the Diffusion Models}\label{app:variants}
\setcounter{table}{0}
\renewcommand{\thetable}{A.\arabic{table}}

\setcounter{figure}{0}
\renewcommand{\thefigure}{A.\arabic{figure}}

\setcounter{equation}{0}
\renewcommand{\theequation}{A.\arabic{equation}}

\begin{figure*}[pos=!ht] 
        \centering
        \includegraphics[width=\textwidth]{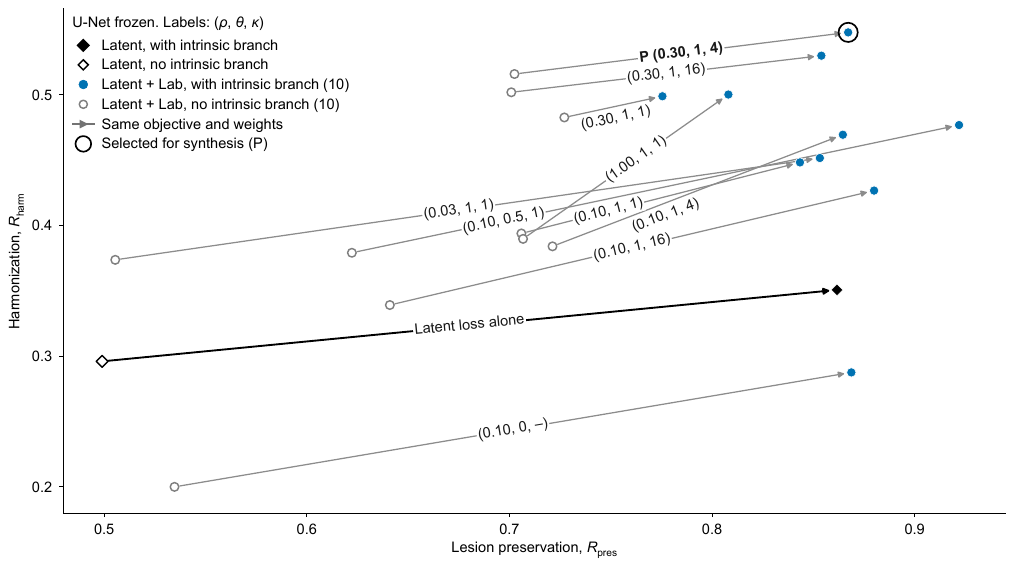}
        \caption{Effect of the intrinsic branch on the scores of the harmonization model with the U-Net frozen. Each arrow joins two variants trained with the same objective and weights, from the variant without the intrinsic branch to the variant with it, which used the full intrinsic input. Labels give the weights $(\rho, \theta, \kappa)$ of the latent + Lab objective; with $\theta = 0$, $\kappa$ has no effect. Points are three-seed means (Table~\ref{tbl:S1}).}
        \label{fig:harm-branch}
\end{figure*}

This appendix defines the latent + RGB and latent + Lab objectives of Section~\ref{sec:diffusion} and their weights, defines the selection scores of the two models and how they were measured, and gives the settings and scores of the variants (Tables~\ref{tbl:S1} to \ref{tbl:S3}; Fig.~\ref{fig:harm-branch}).
\par
\subsection{Training Objectives}\label{app:objectives}
The notation follows Eq.~\ref{eq:latent}. To compute the RGB and Lab terms at each training step, the predicted noise $\hat{\boldsymbol{\epsilon}}$ was removed from the noised latent to give an estimate $\hat{\mathbf{z}}_0$ of the target latent $\mathbf{z}_0$, $\hat{\mathbf{z}}_0$ was decoded into an image $\hat{\mathbf{x}}$ by the VAE decoder of Stable Diffusion, and $\hat{\mathbf{x}}$ was compared with the target window $\mathbf{x}$. Each image-space term was averaged over the leaf mask $M$, the pixels of the edited leaf in the window, with the average written $\langle\cdot\rangle_M$. Each term was also weighted by $\bar{\alpha}_t$, the signal fraction of the noise schedule at timestep $t$, so that reconstructions from high noise levels counted less.
\par
The latent + RGB objective added the squared RGB error of the reconstruction, which penalized pixelwise color differences within the leaf:
\begin{align}
\mathcal{L} &= \mathcal{L}_{\mathrm{latent}} + \lambda_{\mathrm{RGB}}\,\mathcal{L}_{\mathrm{RGB}}, \label{eq:rgb-obj}\\
\mathcal{L}_{\mathrm{RGB}} &= \big\langle \lVert \hat{\mathbf{x}}_i - \mathbf{x}_i \rVert^2 \big\rangle_M, \label{eq:rgb}
\end{align}
where $\mathbf{x}_i$ is the RGB value of pixel $i$, in $[0,1]$, and $\lambda_{\mathrm{RGB}}$ sets the weight of the RGB term.
\par
The latent + Lab objective converted both images to Lab and separated the error into lightness, mean chroma, and within-leaf chroma variation, so that each could be weighted independently:
\begin{align}
\mathcal{L} &= \mathcal{L}_{\mathrm{latent}} + \lambda_L\,\mathcal{L}_L + \lambda_{\mathrm{cast}}\,\mathcal{L}_{\mathrm{cast}} \nonumber\\
&\quad + \lambda_{\mathrm{struct}}\,\mathcal{L}_{\mathrm{struct}}, \label{eq:lab-obj}\\
\mathcal{L}_L &= \big\langle (\hat{L}_i - L_i)^2 \big\rangle_M, \label{eq:lab-l}\\
\mathcal{L}_{\mathrm{cast}} &= \lVert \bar{\hat{\mathbf{c}}} - \bar{\mathbf{c}} \rVert^2, \label{eq:lab-cast}\\
\mathcal{L}_{\mathrm{struct}} &= \big\langle \lVert (\hat{\mathbf{c}}_i - \bar{\hat{\mathbf{c}}}) - (\mathbf{c}_i - \bar{\mathbf{c}}) \rVert^2 \big\rangle_M, \label{eq:lab-struct}
\end{align}
where $L_i$ and $\mathbf{c}_i = (a_i, b_i)$ are the lightness and chroma of pixel $i$, and $\bar{\mathbf{c}}$ is the mean chroma over $M$. $\mathcal{L}_{\mathrm{cast}}$ compares the mean chroma of the reconstructed and target leaves, that is, the overall tint. $\mathcal{L}_{\mathrm{struct}}$ compares the deviations from that mean, that is, the color pattern inside the leaf, which carries the lesions. A plain chroma error weights the two parts equally; the split lets each take its own weight. $\lambda_L$, $\lambda_{\mathrm{cast}}$, and $\lambda_{\mathrm{struct}}$ set the weights of the lightness, mean-chroma, and chroma-pattern terms, respectively.
\par
The weights $\lambda_{\mathrm{RGB}}$, $\lambda_L$, $\lambda_{\mathrm{cast}}$, and $\lambda_{\mathrm{struct}}$ were set from the numerical scales of the loss terms, which differed from term to term. The mean value of each term was first measured on a reference run trained with the latent loss alone. The weights were then chosen so that the combined image-space contribution was $\rho$ times the latent loss on that run. For example, $\rho = 0.1$ gave the image-space terms a combined contribution equal to 10\% of the latent loss. For the RGB objective, this contribution was assigned entirely to the RGB term. For the Lab objective, a fraction $\theta$ was assigned to the two chroma terms together and the remaining $1-\theta$ to lightness, and the structure weight was set to $\kappa$ times the cast weight. The resulting weights were:
\begin{equation}
\begin{aligned}
\lambda_{\mathrm{RGB}} &= \rho\,\frac{\mu_{\mathrm{latent}}}{\mu_{\mathrm{RGB}}}, \\
\lambda_{L} &= (1-\theta)\,\rho\,\frac{\mu_{\mathrm{latent}}}{\mu_{L}}, \\
\lambda_{\mathrm{cast}} &= \theta\rho\,\frac{\mu_{\mathrm{latent}}}{\mu_{\mathrm{cast}} + \kappa\,\mu_{\mathrm{struct}}}, \\
\lambda_{\mathrm{struct}} &= \kappa\,\lambda_{\mathrm{cast}},
\end{aligned}
\label{eq:weights}
\end{equation}
where $\mu_k$ is the mean value of term $k$ on the reference run. All weights were held fixed during training.

\subsection{Selection Scores of the Harmonization Model}\label{app:scores}
For $R_{\mathrm{pres}}$ (Section~\ref{sec:harmonization}), each of the 12 held-out leaves was pasted into four tiles of its own, 48 tiles in all, drawn at random from the healthy and diseased tiles of images not used to train the diffusion models (Section~\ref{sec:tile-annotation}). For each paste, a $512 \times 512$~px window was cropped at random from the tile, and the leaf, cut out with its mask, was scaled to cover a random 10 to 35\% of the window and placed at a random position. Unlike at generation, the leaf was neither placed over a healthy leaf nor rotated. Each of the 48 pasted windows was then edited at $s = 0.65$ by the three seed models of every variant, giving 144 edited windows per variant.
\par
The preservation score $R_{\mathrm{pres}}$, defined for this study, measured whether a lesion kept its color contrast against the healthy tissue of the same leaf. Each held-out leaf was divided into lesion and healthy pixels by thresholds in Lab, with uncertain pixels left out, and this division was carried into each window together with the leaf. The contrast of a window was the distance between the mean chroma of its lesion pixels and that of its healthy pixels, $d = \lVert \bar{\mathbf{c}}_{\mathrm{lesion}} - \bar{\mathbf{c}}_{\mathrm{healthy}} \rVert$, and
\begin{equation}
R_{\mathrm{pres}} = \frac{d_{\mathrm{edited}}}{d_{\mathrm{input}}},
\label{eq:rpres}
\end{equation}
where $d_{\mathrm{input}}$ and $d_{\mathrm{edited}}$ are the contrasts of the pasted window before and after editing, measured on the same pixels. The score $R_{\mathrm{pres}}$ is 1 when the contrast is fully preserved and 0 when the lesion takes on the color of the healthy tissue. Because a uniform change in the tint of the whole leaf moves both means together, $R_{\mathrm{pres}}$ is nearly insensitive to the tint change that harmonization is meant to make. The $R_{\mathrm{pres}}$ of a variant was the mean over its 144 edited windows.
\par
The harmonization score $R_{\mathrm{harm}}$, also defined for this study, measured how much of the leaf's color error the model removed:
\begin{equation}
R_{\mathrm{harm}} = 1 - \frac{\lVert \bar{\mathbf{c}}_{\mathrm{edited}} - \bar{\mathbf{c}}_{\mathrm{target}} \rVert}{\lVert \bar{\mathbf{c}}_{\mathrm{input}} - \bar{\mathbf{c}}_{\mathrm{target}} \rVert},
\label{eq:rharm}
\end{equation}
where $\bar{\mathbf{c}}_{\mathrm{input}}$, $\bar{\mathbf{c}}_{\mathrm{edited}}$, and $\bar{\mathbf{c}}_{\mathrm{target}}$ denote the mean chroma over the leaf mask $M$ in the input, edited, and target windows. The score $R_{\mathrm{harm}}$ is 1 when the error is fully removed, 0 when none is removed, and negative when the edit moves the leaf further from the target.
\par
$R_{\mathrm{harm}}$ was measured on the validation pairs of the first direction, made from the 209 vineyard validation windows, for which the original window served as the target. Pairs whose color error was too small to measure, including the unchanged pairs, were excluded, leaving 1,096 pairs. The score was averaged over the pairs of each window, and the median over the windows was then averaged over the three seed models. The median was used because $R_{\mathrm{harm}}$ divides by the input's color error: when the perturbation shifted a leaf's chroma only slightly, a small remaining error after editing gives a strongly negative value (an input 2 units from the target and an output 4 units away give $R_{\mathrm{harm}} = -1$). A mean over windows would be pulled down by these few windows, whereas the median is barely affected.

\subsection{Selection Scores of the In-Place Translation Model}\label{app:trans-scores}

For $R_{\mathrm{dis}}$ (Section~\ref{sec:translation}), each converted window was paired with a second edit of the same window, made with the same settings and initial noise but with the two tags in Eq.~\ref{eq:cfg} swapped, so that the prediction was steered, with the same $w$, from the diseased tag toward the healthy one. The input leaf was already healthy, but at $s = 0.85$ most of it was redrawn under either tag; this edit, hereafter the healthy twin, therefore showed how the model redrew the leaf without adding disease, and the difference between a converted leaf and its twin isolated the change made by the diseased tag.
\par
The disease judge was trained on a pilot run in which 871 healthy vineyard leaves, from images not used for validation, were each converted four times, with different initial noise, by each of two preliminary translation models. The resulting 6,968 leaves were sorted visually into three groups: 2,585 kept (realistic and diseased enough), 2,468 not realistic, and 1,915 not diseased enough, and the judge learned to separate the last group from the other two. The leaves were split by canopy image into training, validation, and test sets (about 70, 15, and 15\% of the leaves), so that no image contributed to more than one set, and the judge was trained on the training set. It was a one-layer logistic regression on the features of a frozen, pretrained DINOv2 ViT-B/14~\citep{oquab2024dinov2}, trained with a cross-entropy loss and an L2 penalty. Each window was resized to $518 \times 518$~px, which DINOv2 divides into $37 \times 37$ patches of $14 \times 14$~px, each encoded as a 768-dimensional token. The tokens of the patches at least half covered by the leaf mask were averaged and normalized to unit length, giving one feature vector for the leaf. The input to the judge joined the feature vector of the converted leaf with its differences from those of the input leaf and of its healthy twin (2,304 dimensions, standardized).
\par
The judge reached an area under the receiver operating characteristic curve (AUROC) of 0.917 on the validation set and 0.898 on the test set. Its L2 penalty was fixed in advance, so the validation set was used only to report this score.
\par
For $R_{\mathrm{real}}$, each leaf was sorted into the same three groups as in the pilot run, and the leaves judged realistic were those sorted as kept or not diseased enough. This score was taken from the sorting rather than from a second judge trained in the same way to separate realistic from unrealistic leaves, because that judge did not rank the variants as the visual sorting did.
\begin{table*}[width=\textwidth,cols=10,pos=!ht] 
\caption{Every variant of the harmonization model, its settings, and its scores. Scores are three-seed means, with the lowest and highest seed in parentheses.}\label{tbl:S1}
\footnotesize
\begin{tabular*}{\tblwidth}{@{} LLRRRLRRCC@{}}
\toprule
U-Net & Objective & $\rho$ & $\theta$ & $\kappa$ & Intrinsic input & $R_{\mathrm{pres}}$ & $R_{\mathrm{harm}}$ & Front & Pick \\
\midrule
\multicolumn{10}{@{}l}{\textit{Reference configuration}} \\
fine-tuned & latent & -- & -- & -- & full & 0.766 (0.717--0.836) & 0.525 (0.495--0.563) &  &  \\
\addlinespace
\multicolumn{10}{@{}l}{\textit{Changed from the reference}} \\
fine-tuned & latent + Lab & 0.10 & 0.5 & 1 & full & 0.761 (0.712--0.789) & 0.621 (0.583--0.674) &  &  \\
fine-tuned & latent + Lab & 0.30 & 1 & 4 & full & 0.699 (0.670--0.733) & 0.662 (0.629--0.683) & $\bullet$ &  \\
fine-tuned & latent + Lab & 0.30 & 1 & 16 & full & 0.782 (0.718--0.871) & 0.656 (0.596--0.694) & $\bullet$ & H \\
fine-tuned & latent + Lab & 1.00 & 1 & 1 & full & 0.728 (0.695--0.754) & 0.588 (0.582--0.592) &  &  \\
frozen & latent & -- & -- & -- & full & 0.862 (0.784--0.905) & 0.351 (0.325--0.370) &  &  \\
\addlinespace
\multicolumn{10}{@{}l}{\textit{Changed from the frozen-U-Net variant}} \\
frozen & latent + Lab & 0.03 & 1 & 1 & full & 0.853 (0.769--0.899) & 0.452 (0.391--0.518) &  &  \\
frozen & latent + Lab & 0.10 & 0 & -- & full & 0.869 (0.809--0.946) & 0.288 (0.250--0.318) &  &  \\
frozen & latent + Lab & 0.10 & 0.5 & 1 & full & 0.922 (0.847--0.975) & 0.477 (0.428--0.506) & $\bullet$ &  \\
frozen & latent + Lab & 0.10 & 1 & 1 & full & 0.843 (0.833--0.855) & 0.448 (0.404--0.481) &  &  \\
frozen & latent + Lab & 0.10 & 1 & 4 & full & 0.865 (0.844--0.878) & 0.469 (0.448--0.497) &  &  \\
frozen & latent + Lab & 0.10 & 1 & 16 & full & 0.880 (0.853--0.897) & 0.427 (0.407--0.445) &  &  \\
frozen & latent + Lab & 0.30 & 1 & 1 & full & 0.776 (0.717--0.835) & 0.499 (0.458--0.522) &  &  \\
frozen & latent + Lab & 0.30 & 1 & 4 & full & 0.867 (0.827--0.896) & 0.548 (0.541--0.561) & $\bullet$ & P \\
frozen & latent + Lab & 0.30 & 1 & 16 & full & 0.854 (0.804--0.890) & 0.530 (0.502--0.549) &  &  \\
frozen & latent + Lab & 1.00 & 1 & 1 & full & 0.808 (0.738--0.925) & 0.500 (0.478--0.523) &  &  \\
frozen & latent + RGB & 0.03 & -- & -- & full & 0.834 (0.773--0.888) & 0.407 (0.345--0.441) &  &  \\
frozen & latent + RGB & 0.10 & -- & -- & full & 0.804 (0.702--0.911) & 0.431 (0.391--0.471) &  &  \\
frozen & latent + RGB & 0.30 & -- & -- & full & 0.801 (0.680--0.911) & 0.425 (0.400--0.441) &  &  \\
frozen & latent + RGB & 1.00 & -- & -- & full & 0.708 (0.685--0.720) & 0.429 (0.366--0.489) &  &  \\
frozen & latent & -- & -- & -- & none & 0.499 (0.470--0.517) & 0.296 (0.290--0.304) &  &  \\
frozen & latent & -- & -- & -- & albedo & 0.857 (0.847--0.873) & 0.389 (0.357--0.414) &  &  \\
frozen & latent & -- & -- & -- & shading & 0.567 (0.525--0.609) & 0.312 (0.287--0.332) &  &  \\
frozen & latent & -- & -- & -- & masked & 0.386 (0.341--0.435) & 0.327 (0.292--0.346) &  &  \\
\addlinespace
\multicolumn{10}{@{}l}{\textit{Changed from the variant without the intrinsic branch}} \\
frozen & latent + Lab & 0.03 & 1 & 1 & none & 0.505 (0.504--0.508) & 0.374 (0.367--0.378) &  &  \\
frozen & latent + Lab & 0.10 & 0 & -- & none & 0.535 (0.511--0.559) & 0.200 (0.194--0.211) &  &  \\
frozen & latent + Lab & 0.10 & 0.5 & 1 & none & 0.622 (0.536--0.789) & 0.379 (0.373--0.390) &  &  \\
frozen & latent + Lab & 0.10 & 1 & 1 & none & 0.706 (0.587--0.775) & 0.394 (0.379--0.419) &  &  \\
frozen & latent + Lab & 0.10 & 1 & 4 & none & 0.721 (0.556--0.804) & 0.384 (0.356--0.434) &  &  \\
frozen & latent + Lab & 0.10 & 1 & 16 & none & 0.641 (0.551--0.799) & 0.339 (0.311--0.383) &  &  \\
frozen & latent + Lab & 0.30 & 1 & 1 & none & 0.727 (0.715--0.734) & 0.483 (0.471--0.489) &  &  \\
frozen & latent + Lab & 0.30 & 1 & 4 & none & 0.703 (0.682--0.727) & 0.516 (0.490--0.540) &  &  \\
frozen & latent + Lab & 0.30 & 1 & 16 & none & 0.701 (0.674--0.733) & 0.502 (0.481--0.525) &  &  \\
frozen & latent + Lab & 1.00 & 1 & 1 & none & 0.707 (0.678--0.737) & 0.390 (0.363--0.415) &  &  \\
\bottomrule
\end{tabular*}

\vspace{4pt}
\parbox{\tblwidth}{\footnotesize Groups and settings as in Table~\ref{tbl:harm-ablations}. Fine-tuned: all U-Net weights trained. Full: the albedo and shading of the whole window. $\rho$, $\theta$, $\kappa$: the loss weights of Eq.~\ref{eq:weights}; with $\theta = 0$, $\kappa$ has no effect. $R_{\mathrm{pres}}$ and $R_{\mathrm{harm}}$: Eqs.~\ref{eq:rpres} and \ref{eq:rharm}. Front: on the Pareto front of the 34 variants. Pick: the two variants used for synthesis.}
\end{table*}

\begin{table*}[width=\textwidth,cols=9,pos=!ht] 
\caption{Every variant of the in-place translation model, its settings, and its scores. $R_{\mathrm{real}}$: the fraction of converted leaves judged realistic in the visual sorting. $R_{\mathrm{dis}}$: three-seed mean, with the lowest and highest seed in parentheses.}\label{tbl:S2}
\footnotesize
\begin{tabular*}{\tblwidth}{@{} LLRRRLRRC@{}}
\toprule
U-Net & Objective & $\rho$ & $\theta$ & $\kappa$ & Intrinsic input & $R_{\mathrm{real}}$ & $R_{\mathrm{dis}}$ & Pick \\
\midrule
\multicolumn{9}{@{}l}{\textit{Reference configuration}} \\
fine-tuned & latent & -- & -- & -- & masked & 0.98 & 0.298 (0.292--0.307) &  \\
\addlinespace
\multicolumn{9}{@{}l}{\textit{Changed from the reference}} \\
fine-tuned & latent + Lab & 0.10 & 0.5 & 1 & masked & 0.98 & 0.241 (0.227--0.255) &  \\
fine-tuned & latent + Lab & 0.10 & 1 & 1 & masked & 0.98 & 0.226 (0.207--0.240) &  \\
fine-tuned & latent + Lab & 0.30 & 1 & 1 & masked & 0.98 & 0.271 (0.245--0.286) &  \\
fine-tuned & latent + Lab & 0.30 & 1 & 4 & masked & 1.00 & 0.254 (0.236--0.263) &  \\
fine-tuned & latent + Lab & 0.30 & 1 & 16 & masked & 1.00 & 0.260 (0.246--0.278) &  \\
fine-tuned & latent + Lab & 1.00 & 0.5 & 1 & masked & 1.00 & 0.368 (0.342--0.396) &  \\
fine-tuned & latent + Lab & 1.00 & 1 & 1 & masked & 0.94 & 0.369 (0.322--0.405) &  \\
fine-tuned & latent + Lab & 1.00 & 1 & 4 & masked & 0.98 & 0.302 (0.280--0.333) &  \\
frozen & latent & -- & -- & -- & masked & 1.00 & 0.488 (0.476--0.497) & R \\
fine-tuned & latent & -- & -- & -- & full & 1.00 & 0.090 (0.089--0.091) &  \\
fine-tuned & latent & -- & -- & -- & shading masked & 1.00 & 0.124 (0.116--0.129) &  \\
fine-tuned & latent & -- & -- & -- & mask only & 0.96 & 0.449 (0.446--0.451) &  \\
fine-tuned & latent & -- & -- & -- & none & 0.82 & 0.708 (0.688--0.727) & C \\
\addlinespace
\multicolumn{9}{@{}l}{\textit{Changed from the frozen-U-Net variant}} \\
frozen & latent & -- & -- & -- & none & 0.30 & 0.924 (0.918--0.936) &  \\
\bottomrule
\end{tabular*}

\vspace{4pt}
\parbox{\tblwidth}{\footnotesize Groups and settings as in Table~\ref{tbl:trans-ablations}; all variants at 20,000 steps with EMA weights. $\rho$, $\theta$, $\kappa$: the loss weights of Eq.~\ref{eq:weights}. $R_{\mathrm{real}}$: from 50 leaves converted by the seed-123 model of each variant. $R_{\mathrm{dis}}$: the disease judge's mean probability that a converted leaf is diseased enough, over the 166 healthy validation windows. Pick: the two variants used for synthesis.}
\end{table*}

\begin{table*}[width=\textwidth,cols=11,pos=!ht] 
\caption{Scores of the variants trained for both 20,000 and 40,000 steps. For each model, the number of steps used comes first. Scores are three-seed means.}\label{tbl:S3}
\footnotesize
\begin{tabular*}{\tblwidth}{@{} LLRRRLRRRRC@{}}
\toprule
U-Net & Objective & $\rho$ & $\theta$ & $\kappa$ & Intrinsic input & \multicolumn{4}{c}{Score at each number of steps} & Pick \\
\midrule
\multicolumn{6}{@{}l}{\textit{Harmonization model}} & \multicolumn{2}{c}{$R_{\mathrm{pres}}$} & \multicolumn{2}{c}{$R_{\mathrm{harm}}$} & \\
\cmidrule(lr){7-8}\cmidrule(lr){9-10}
 & & & & & & 40,000 & 20,000 & 40,000 & 20,000 & \\
fine-tuned & latent & -- & -- & -- & full & 0.766 & 0.827 & 0.525 & 0.410 & \\
fine-tuned & latent + Lab & 0.30 & 1 & 16 & full & 0.782 & 0.782 & 0.656 & 0.493 & H \\
frozen & latent & -- & -- & -- & full & 0.862 & 0.872 & 0.351 & 0.244 & \\
frozen & latent + Lab & 0.10 & 0.5 & 1 & full & 0.922 & 0.896 & 0.477 & 0.350 & \\
frozen & latent + Lab & 0.30 & 1 & 4 & full & 0.867 & 0.826 & 0.548 & 0.409 & P \\
frozen & latent & -- & -- & -- & masked & 0.386 & 0.511 & 0.327 & 0.228 & \\
\midrule
\multicolumn{6}{@{}l}{\textit{In-place translation model}} & \multicolumn{2}{c}{$R_{\mathrm{dis}}$} & & & \\
\cmidrule(lr){7-8}
 & & & & & & 20,000 & 40,000 & & & \\
fine-tuned & latent & -- & -- & -- & masked & 0.298 & 0.188 & & & \\
fine-tuned & latent + Lab & 0.10 & 0.5 & 1 & masked & 0.241 & 0.162 & & & \\
fine-tuned & latent + Lab & 0.10 & 1 & 1 & masked & 0.226 & 0.156 & & & \\
fine-tuned & latent + Lab & 0.30 & 1 & 1 & masked & 0.271 & 0.160 & & & \\
fine-tuned & latent + Lab & 0.30 & 1 & 4 & masked & 0.254 & 0.153 & & & \\
fine-tuned & latent + Lab & 0.30 & 1 & 16 & masked & 0.260 & 0.157 & & & \\
fine-tuned & latent + Lab & 1.00 & 0.5 & 1 & masked & 0.368 & 0.192 & & & \\
fine-tuned & latent + Lab & 1.00 & 1 & 1 & masked & 0.369 & 0.192 & & & \\
fine-tuned & latent + Lab & 1.00 & 1 & 4 & masked & 0.302 & 0.151 & & & \\
frozen & latent & -- & -- & -- & masked & 0.488 & 0.431 & & & R \\
fine-tuned & latent & -- & -- & -- & none & 0.708 & 0.672 & & & C \\
fine-tuned & latent & -- & -- & -- & full & 0.090 & 0.087 & & & \\
fine-tuned & latent & -- & -- & -- & shading masked & 0.124 & 0.107 & & & \\
fine-tuned & latent & -- & -- & -- & mask only & 0.449 & 0.311 & & & \\
frozen & latent & -- & -- & -- & none & 0.924 & 0.943 & & & \\
\bottomrule
\end{tabular*}

\vspace{4pt}
\parbox{\tblwidth}{\footnotesize Settings as in Tables~\ref{tbl:S1} and \ref{tbl:S2}; the first row of each model is its reference configuration. The harmonization model used the final-step weights at both numbers of steps, and the translation model the EMA weights. Realism was sorted visually at 20,000 steps only and is not compared.}
\end{table*}

\clearpage
\section{F1 Scores of the Classifiers}\label{app:f1}
\setcounter{table}{0}
\renewcommand{\thetable}{B.\arabic{table}}

Tables~\ref{tbl:f1-test} and \ref{tbl:f1-val} give the F1 scores plotted in Fig.~\ref{fig:f1-budgets}, together with the F1 scores of the background and healthy classes.

\begin{table*}[width=\textwidth,cols=6,pos=!ht] 
\caption{F1 scores of the classifier families on the 2026 test set at each training budget.}\label{tbl:f1-test}
\footnotesize\setlength{\tabcolsep}{2.5pt}
\begin{tabular*}{\tblwidth}{@{} L@{\extracolsep{\fill}}CCCCC@{}}
\toprule
 & \multicolumn{5}{c}{Training budget (images)} \\
\cmidrule(l){2-6}
Classifier & 5 & 10 & 20 & 40 & 62 \\
\midrule
\multicolumn{6}{@{}l}{\textit{Macro-F1}} \\
Real-only & 0.537 {\scriptsize(0.527--0.552)} & 0.607 {\scriptsize(0.597--0.616)} & 0.619 {\scriptsize(0.605--0.631)} & 0.639 {\scriptsize(0.620--0.659)} & 0.689 {\scriptsize(0.672--0.701)} \\
Real-only (ImageNet) & 0.537 {\scriptsize(0.531--0.552)} & 0.574 {\scriptsize(0.556--0.598)} & 0.597 {\scriptsize(0.580--0.611)} & 0.606 {\scriptsize(0.593--0.615)} & 0.648 {\scriptsize(0.626--0.667)} \\
Real+Paste & 0.713 {\scriptsize(0.700--0.740)} & 0.767 {\scriptsize(0.749--0.776)} & 0.792 {\scriptsize(0.776--0.822)} & 0.813 {\scriptsize(0.784--0.841)} & 0.822 {\scriptsize(0.806--0.864)} \\
Real+P & 0.786 {\scriptsize(0.775--0.798)} & 0.808 {\scriptsize(0.800--0.822)} & 0.830 {\scriptsize(0.824--0.846)} & 0.841 {\scriptsize(0.825--0.854)} & 0.878 {\scriptsize(0.856--0.905)} \\
Real+H & 0.784 {\scriptsize(0.780--0.788)} & 0.802 {\scriptsize(0.795--0.815)} & 0.826 {\scriptsize(0.814--0.840)} & 0.832 {\scriptsize(0.820--0.844)} & 0.861 {\scriptsize(0.837--0.908)} \\
Real+C & 0.855 {\scriptsize(0.843--0.861)} & 0.886 {\scriptsize(0.876--0.897)} & 0.902 {\scriptsize(0.894--0.914)} & 0.913 {\scriptsize(0.905--0.921)} & 0.937 {\scriptsize(0.932--0.945)} \\
Real+R & 0.858 {\scriptsize(0.842--0.866)} & 0.885 {\scriptsize(0.877--0.900)} & 0.897 {\scriptsize(0.879--0.905)} & 0.912 {\scriptsize(0.906--0.923)} & 0.915 {\scriptsize(0.892--0.928)} \\
\addlinespace
\multicolumn{6}{@{}l}{\textit{Background-class F1}} \\
Real-only & 0.920 & 0.932 & 0.927 & 0.952 & 0.960 \\
Real-only (ImageNet) & 0.941 & 0.939 & 0.936 & 0.957 & 0.962 \\
Real+Paste & 0.909 & 0.922 & 0.931 & 0.960 & 0.961 \\
Real+P & 0.925 & 0.932 & 0.943 & 0.958 & 0.969 \\
Real+H & 0.925 & 0.939 & 0.937 & 0.962 & 0.975 \\
Real+C & 0.923 & 0.935 & 0.936 & 0.960 & 0.970 \\
Real+R & 0.927 & 0.930 & 0.927 & 0.957 & 0.968 \\
\addlinespace
\multicolumn{6}{@{}l}{\textit{Diseased-class F1}} \\
Real-only & 0.110 {\scriptsize(0.089--0.143)} & 0.273 {\scriptsize(0.249--0.292)} & 0.311 {\scriptsize(0.284--0.338)} & 0.331 {\scriptsize(0.289--0.374)} & 0.444 {\scriptsize(0.409--0.482)} \\
Real-only (ImageNet) & 0.081 {\scriptsize(0.062--0.112)} & 0.181 {\scriptsize(0.124--0.246)} & 0.244 {\scriptsize(0.200--0.273)} & 0.237 {\scriptsize(0.219--0.260)} & 0.338 {\scriptsize(0.280--0.396)} \\
Real+Paste & 0.594 {\scriptsize(0.552--0.665)} & 0.688 {\scriptsize(0.662--0.704)} & 0.725 {\scriptsize(0.683--0.781)} & 0.731 {\scriptsize(0.680--0.784)} & 0.749 {\scriptsize(0.708--0.826)} \\
Real+P & 0.741 {\scriptsize(0.716--0.767)} & 0.771 {\scriptsize(0.752--0.794)} & 0.796 {\scriptsize(0.783--0.830)} & 0.799 {\scriptsize(0.782--0.822)} & 0.851 {\scriptsize(0.821--0.888)} \\
Real+H & 0.729 {\scriptsize(0.714--0.737)} & 0.746 {\scriptsize(0.729--0.765)} & 0.796 {\scriptsize(0.777--0.825)} & 0.780 {\scriptsize(0.758--0.803)} & 0.820 {\scriptsize(0.783--0.895)} \\
Real+C & 0.852 {\scriptsize(0.838--0.863)} & 0.893 {\scriptsize(0.876--0.912)} & 0.924 {\scriptsize(0.911--0.934)} & 0.916 {\scriptsize(0.905--0.927)} & 0.939 {\scriptsize(0.933--0.951)} \\
Real+R & 0.851 {\scriptsize(0.828--0.867)} & 0.893 {\scriptsize(0.878--0.916)} & 0.920 {\scriptsize(0.909--0.933)} & 0.914 {\scriptsize(0.904--0.923)} & 0.907 {\scriptsize(0.870--0.924)} \\
\addlinespace
\multicolumn{6}{@{}l}{\textit{Healthy-class F1}} \\
Real-only & 0.582 & 0.615 & 0.619 & 0.632 & 0.663 \\
Real-only (ImageNet) & 0.588 & 0.603 & 0.609 & 0.623 & 0.644 \\
Real+Paste & 0.636 & 0.691 & 0.721 & 0.747 & 0.757 \\
Real+P & 0.691 & 0.722 & 0.752 & 0.766 & 0.814 \\
Real+H & 0.698 & 0.720 & 0.745 & 0.755 & 0.789 \\
Real+C & 0.790 & 0.830 & 0.846 & 0.862 & 0.901 \\
Real+R & 0.795 & 0.830 & 0.844 & 0.866 & 0.871 \\
\bottomrule
\end{tabular*}

\vspace{4pt}
\parbox{\tblwidth}{\footnotesize Each value is the mean over the runs of a family, at the last checkpoint: 15 runs at 5 to 40 images (three random orders $\times$ five seeds) and five at 62 images. In parentheses, for macro-F1 and diseased-class F1: the lowest and highest of the five seed means, where at 5 to 40 images a seed mean is the mean over the three random orders. The test set holds 500 tiles from 60 images: 125 background, 214 diseased, and 161 healthy. Differences given in the text were computed before rounding.}
\end{table*}

\begin{table*}[width=\textwidth,cols=6,pos=!ht] 
\caption{F1 scores of the classifier families on the 2024 validation cameras at each training budget.}\label{tbl:f1-val}
\footnotesize\setlength{\tabcolsep}{2.5pt}
\begin{tabular*}{\tblwidth}{@{} L@{\extracolsep{\fill}}CCCCC@{}}
\toprule
 & \multicolumn{5}{c}{Training budget (images)} \\
\cmidrule(l){2-6}
Classifier & 5 & 10 & 20 & 40 & 62 \\
\midrule
\multicolumn{6}{@{}l}{\textit{Macro-F1}} \\
Real-only & 0.703 {\scriptsize(0.694--0.711)} & 0.821 {\scriptsize(0.801--0.840)} & 0.854 {\scriptsize(0.843--0.866)} & 0.906 {\scriptsize(0.889--0.917)} & 0.942 {\scriptsize(0.933--0.947)} \\
Real-only (ImageNet) & 0.718 {\scriptsize(0.700--0.729)} & 0.808 {\scriptsize(0.800--0.823)} & 0.845 {\scriptsize(0.835--0.850)} & 0.890 {\scriptsize(0.879--0.900)} & 0.927 {\scriptsize(0.918--0.936)} \\
Real+Paste & 0.839 {\scriptsize(0.818--0.856)} & 0.876 {\scriptsize(0.856--0.893)} & 0.899 {\scriptsize(0.890--0.909)} & 0.921 {\scriptsize(0.905--0.941)} & 0.940 {\scriptsize(0.912--0.961)} \\
Real+P & 0.894 {\scriptsize(0.876--0.913)} & 0.889 {\scriptsize(0.883--0.894)} & 0.904 {\scriptsize(0.891--0.916)} & 0.917 {\scriptsize(0.910--0.923)} & 0.940 {\scriptsize(0.922--0.948)} \\
Real+H & 0.890 {\scriptsize(0.875--0.902)} & 0.897 {\scriptsize(0.884--0.915)} & 0.914 {\scriptsize(0.889--0.933)} & 0.925 {\scriptsize(0.922--0.929)} & 0.937 {\scriptsize(0.911--0.954)} \\
Real+C & 0.923 {\scriptsize(0.916--0.926)} & 0.923 {\scriptsize(0.912--0.934)} & 0.929 {\scriptsize(0.922--0.938)} & 0.938 {\scriptsize(0.933--0.943)} & 0.948 {\scriptsize(0.941--0.958)} \\
Real+R & 0.934 {\scriptsize(0.927--0.938)} & 0.941 {\scriptsize(0.935--0.949)} & 0.944 {\scriptsize(0.937--0.957)} & 0.943 {\scriptsize(0.935--0.949)} & 0.950 {\scriptsize(0.941--0.958)} \\
\addlinespace
\multicolumn{6}{@{}l}{\textit{Background-class F1}} \\
Real-only & 0.971 & 0.981 & 0.980 & 0.984 & 0.988 \\
Real-only (ImageNet) & 0.982 & 0.985 & 0.983 & 0.987 & 0.988 \\
Real+Paste & 0.969 & 0.979 & 0.980 & 0.984 & 0.988 \\
Real+P & 0.975 & 0.978 & 0.981 & 0.979 & 0.985 \\
Real+H & 0.976 & 0.979 & 0.981 & 0.982 & 0.985 \\
Real+C & 0.975 & 0.981 & 0.980 & 0.982 & 0.987 \\
Real+R & 0.977 & 0.981 & 0.981 & 0.983 & 0.985 \\
\addlinespace
\multicolumn{6}{@{}l}{\textit{Diseased-class F1}} \\
Real-only & 0.293 {\scriptsize(0.267--0.334)} & 0.596 {\scriptsize(0.547--0.644)} & 0.683 {\scriptsize(0.648--0.712)} & 0.799 {\scriptsize(0.762--0.825)} & 0.878 {\scriptsize(0.861--0.892)} \\
Real-only (ImageNet) & 0.316 {\scriptsize(0.269--0.351)} & 0.560 {\scriptsize(0.532--0.592)} & 0.660 {\scriptsize(0.635--0.676)} & 0.760 {\scriptsize(0.734--0.784)} & 0.846 {\scriptsize(0.831--0.864)} \\
Real+Paste & 0.662 {\scriptsize(0.587--0.707)} & 0.750 {\scriptsize(0.711--0.783)} & 0.803 {\scriptsize(0.786--0.822)} & 0.843 {\scriptsize(0.811--0.885)} & 0.879 {\scriptsize(0.814--0.925)} \\
Real+P & 0.788 {\scriptsize(0.755--0.834)} & 0.786 {\scriptsize(0.771--0.795)} & 0.814 {\scriptsize(0.789--0.838)} & 0.839 {\scriptsize(0.823--0.857)} & 0.882 {\scriptsize(0.841--0.901)} \\
Real+H & 0.777 {\scriptsize(0.738--0.809)} & 0.799 {\scriptsize(0.774--0.841)} & 0.834 {\scriptsize(0.785--0.875)} & 0.856 {\scriptsize(0.851--0.865)} & 0.878 {\scriptsize(0.821--0.921)} \\
Real+C & 0.856 {\scriptsize(0.836--0.868)} & 0.855 {\scriptsize(0.827--0.876)} & 0.869 {\scriptsize(0.854--0.887)} & 0.887 {\scriptsize(0.874--0.898)} & 0.902 {\scriptsize(0.884--0.922)} \\
Real+R & 0.880 {\scriptsize(0.870--0.891)} & 0.892 {\scriptsize(0.881--0.911)} & 0.898 {\scriptsize(0.885--0.920)} & 0.892 {\scriptsize(0.875--0.902)} & 0.904 {\scriptsize(0.880--0.925)} \\
\addlinespace
\multicolumn{6}{@{}l}{\textit{Healthy-class F1}} \\
Real-only & 0.845 & 0.886 & 0.900 & 0.933 & 0.958 \\
Real-only (ImageNet) & 0.855 & 0.879 & 0.891 & 0.923 & 0.948 \\
Real+Paste & 0.886 & 0.899 & 0.916 & 0.935 & 0.953 \\
Real+P & 0.919 & 0.905 & 0.916 & 0.932 & 0.954 \\
Real+H & 0.918 & 0.912 & 0.926 & 0.936 & 0.947 \\
Real+C & 0.939 & 0.935 & 0.938 & 0.947 & 0.956 \\
Real+R & 0.947 & 0.950 & 0.952 & 0.953 & 0.959 \\
\bottomrule
\end{tabular*}

\vspace{4pt}
\parbox{\tblwidth}{\footnotesize Values as in Table~\ref{tbl:f1-test}. The three validation cameras hold 869 tiles from 38 images: 399 background, 105 diseased, and 365 healthy.}
\end{table*}

\clearpage
\addtocounter{page}{-1}

\end{document}